%% file: main.tex
\pdfoutput=1
\documentclass[10pt,twocolumn,letterpaper]{article}

\usepackage{multirow}
\usepackage{booktabs}
\usepackage{graphicx}
\usepackage{caption}
\usepackage[normalem]{ulem}
\usepackage[pagenumbers]{cvpr} 

\input{preamble}

\definecolor{cvprblue}{rgb}{0.21,0.49,0.74}
\usepackage[pagebackref,breaklinks,colorlinks,allcolors=cvprblue]{hyperref}

\title{\papericon \        TEMPURA: TEMPoral Understanding via Rerouting of Activations to Deeper Layers in Video MLLMs}

\author{
    Keanu Nichols \quad
    Dahye Kim \quad
    Zhuoqi Chen \quad
    Bryan A. Plummer \quad
    Deepti Ghadiyaram \\
    Boston University
}

\input{macros}

\begin{document}
\addtocontents{toc}{\protect\setcounter{tocdepth}{-1}}

\twocolumn[
\maketitle
]

\input{sec/0_abstract}

\input{sec/figure-latex/fig_overview}

\input{sec/1_intro_dg}

\input{sec/2_related_work}
\input{sec/3_1_motivation}

\input{sec/3_2_method}
\input{sec/4_experiments}
\input{sec/5_conclusion}

\clearpage
\newpage

{
    \small
    \bibliographystyle{ieeenat_fullname}
    \bibliography{main}
}

\input{sec/X_suppl}

\end{document}

%% file: preamble.tex
\definecolor{darkorange}{RGB}{204, 85, 0}
\newcommand{\tempura}{\color{darkorange}{TEMPURA}}
\newcommand{\relaytokens}{{\color{darkorange}relay tokens}}
\newcommand{\relaytoken}{{\color{darkorange}relay token}}

\usepackage{colortbl}

\newcommand{\papericon}{\raisebox{-0.15em}{\includegraphics[height=2.3em]{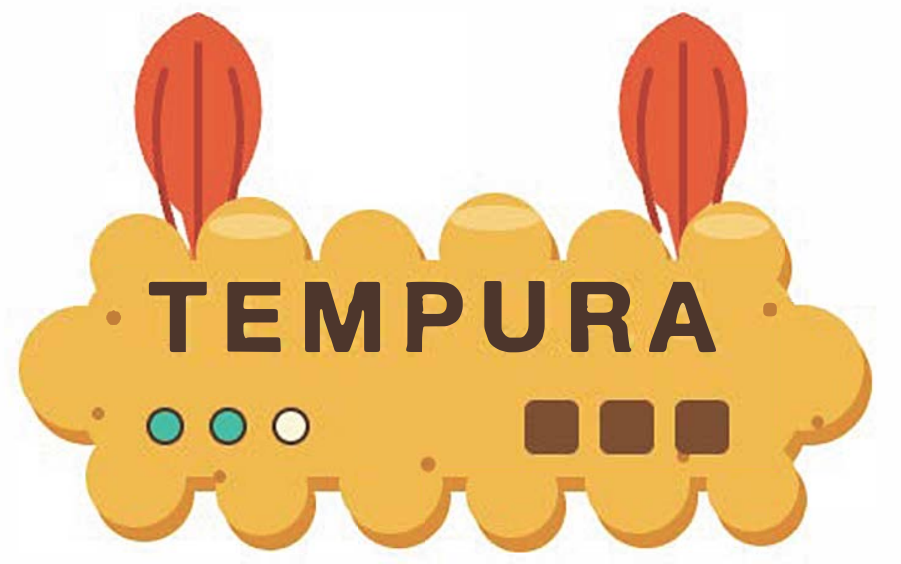}}}

\newcommand{\green}[1]{{\textcolor{ForestGreen}{\textbf{#1}}}}
\newcommand{\red}[1]{{\textcolor{Red}{\textbf{#1}}}}

\definecolor{zeroshotrow}{RGB}{233,224,250} 
\definecolor{nativerow}{RGB}{213,239,241}
\definecolor{onemrow}{RGB}{216,234,251}     
\definecolor{fourmrow}{RGB}{255,230,204}    
\definecolor{elevenrow}{RGB}{253,221,231}      
\definecolor{vc2row}{RGB}{255,244,198}      

%% file: macros.tex
\newcommand{\IVChat}{InternVideo2-Chat-8B}
\newcommand{\VCChat}{VideoChat2-Mistral-7B}
\newcommand{\Qwen}{Qwen2.5-VL-7B}

\newcommand{\FrameMLP}{\texttt{Frame-MLP}}
\newcommand{\LQCA}{\texttt{LQCA}}
\newcommand{\AttnPool}{\texttt{Attn-Pool}}

\newcommand{\AoTPPB}{AoT-PsyPhyBench}

%% file: sec/0_abstract.tex
\begin{abstract}
We study how temporal information is represented and flows through Video-MLLMs to explain their poor fine-grained temporal reasoning. Interpretability-based linear probing reveals that, across MLLMs, intermediate visual-encoder layers are temporally rich, but this signal dilutes toward the final layers. Motivated by this, we introduce {\tempura}, a lightweight framework that routes intermediate visual representations to the language decoder through relay tokens, leaving the native visual pathway intact. We explore three routing designs within {\tempura}, each using as few as $1.1$M parameters with \textup{all pretrained MLLM components frozen}. Regardless of the router, {\tempura} improves average accuracy across eight temporal reasoning and video understanding benchmarks by up to $\textbf{8.2}$ points on \IVChat{}, $\textbf{5.1}$ points on \VCChat{}, and $\textbf{3.1}$ points on \Qwen{}. We further compare {\tempura} against competing approaches and demonstrate superior performance in both temporal reasoning and video understanding. Our findings show where and how MLLMs process temporal signal, and offer a computationally efficient way to resurface it for better performance.

\end{abstract}

%% file: sec/figure-latex/fig_overview.tex
\begin{figure}[t]
    \centering
    \includegraphics[
        width=\columnwidth,
        height=0.33\textheight,
        keepaspectratio
    ]{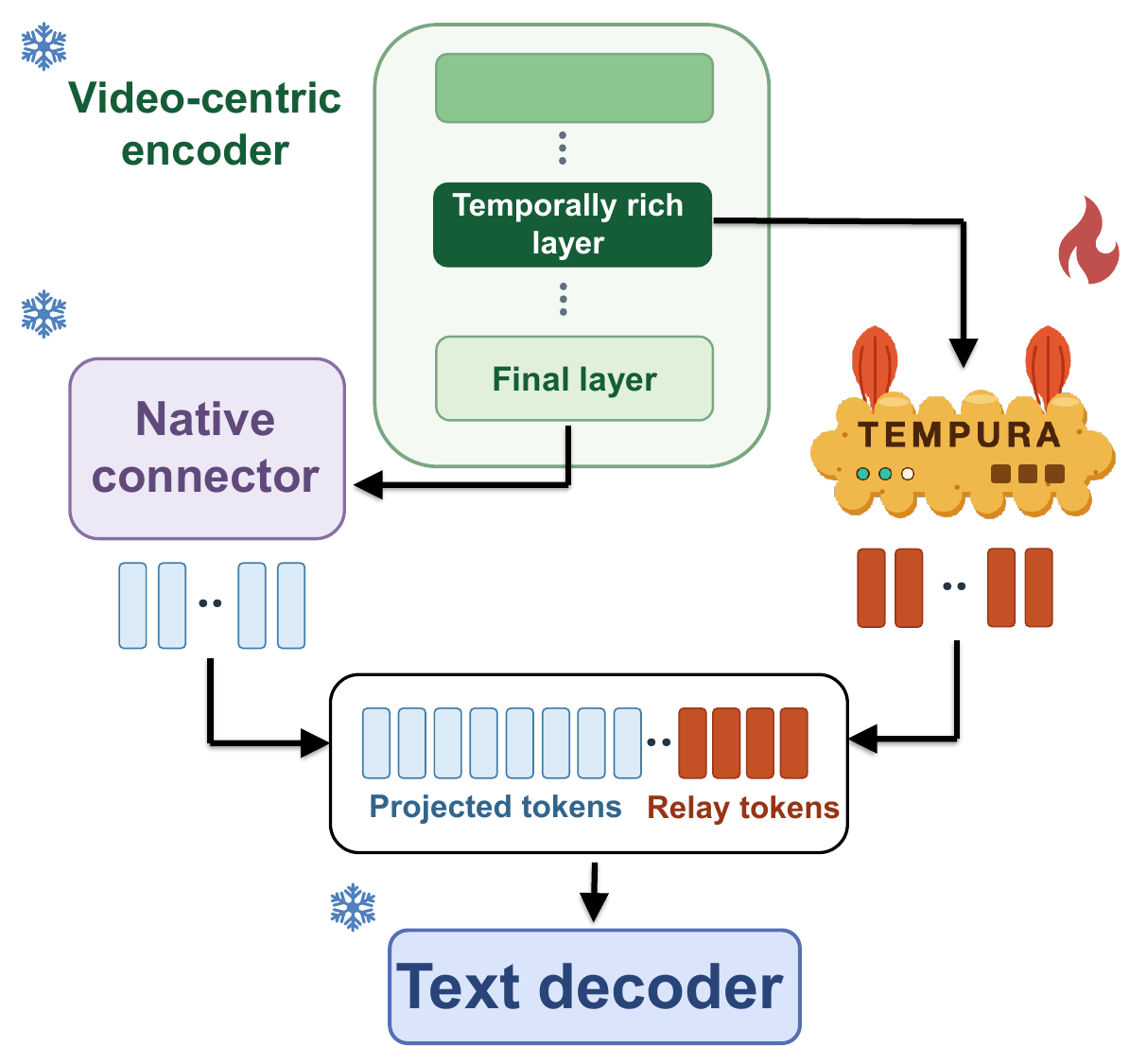}

    \caption{
        \textbf{Overview of TEMPURA's intermediate-layer routing framework.}
        A probe-selected intermediate video-centric visual encoder layer supplies features to a lightweight temporal router, bypassing the deeper encoder layers and native connector. The resulting relay tokens are concatenated with the
        native visual tokens before entering the language decoder.
    }
    \label{fig:tempura_hero}
\end{figure}

%% file: sec/1_intro_dg.tex
\section{Introduction}
\label{sec:intro}
Humans perceive the flow of time effortlessly and build complex reasoning on top of it. Can a multimodal large language model (MLLM) similarly perceive and reason about temporal information? Beyond static, scene-level understanding, an MLLM should be able to tell if a video is playing forward or backward (the concept of arrow of time~\cite{xue2026seeing,psyphybench}), reason about the order of events~\cite{zhang2024vinoground,liu2024tempcompass}, and recognize physically irreversible processes~\cite{psyphybench}. Yet a growing body of work shows that present-day MLLMs struggle
even with these basic temporal tasks~\cite{liu2024tempcompass,tvbench,xue2026seeing,han2026tracing,hong2025motionbench,cai2024temporalbench}. For instance, on TimeBlind~\cite{timeblind}, which tests sensitivity to temporal differences between visually similar videos, Gemini-3.6-Flash scores $57.17\%$ instance accuracy, far below the human $98.2\%$.
This raises the question: \textit{where} is the temporal signal encoded in an MLLM and \textit{how} is it leveraged?
\input{sec/figure-latex/fig_aot}

To answer this, consider how information flows through an MLLM. A visual encoder extracts spatio-temporal representations from its final layer and a connector then transforms them into embeddings compatible with the language decoder~\cite{wang2024internvideo2,li2024mvbench,an2026llavaonevideo2,han2026tracing}. This pipeline suggests three possible failure points: \textbf{(i)} temporal information may never be fully and effectively captured by the visual encoder, or \textbf{(ii)} temporal information is captured in the visual encoder but is lost in the connector, or \textbf{(iii)} temporal information may be diluted by the interactions with language tokens in the decoder. Prior work~\cite{han2026tracing} has used layer-wise probing to show that, for certain Video-LLMs, temporal information is more readily decodable from intermediate representations than from the final layer. Our probing experiments reveal the same pattern in Video-MLLMs with video-centric encoders, as illustrated in \cref{fig:layerwise_aot_linear_probe}. For \IVChat{}~\cite{wang2024internvideo2}, linear probes on the intermediate layer (\texttt{layer 11}) reach $\textbf{81.5\%}$ validation accuracy on the Arrow-of-Time (AoT) task~\cite{han2026tracing} constructed from Something-Something V2 (SSv2) videos~\cite{goyal2017something}, compared with only $56.5\%$ at the final layer (\texttt{layer 38}). This gap suggests that \textit{temporal information is present in the intermediate layers} of the video-centric visual encoder but fails to survive to the final layers responsible for reasoning.

Building on this finding, we introduce \textbf{{\tempura}}, a \textbf{TEMP}oral \textbf{U}nderstanding via \textbf{R}outing \textbf{A}ctivations method that \textit{reroutes} temporal signals which are otherwise diluted in the final layers. Using interpretability-based linear probing, {\tempura} first identifies the layers richest in temporal information, which are typically intermediate layers. It then trains lightweight routers that map these intermediate representations to a small number of relay tokens. These tokens are appended to the projector's output.
We explore three lightweight routing architectures with different aggregation mechanisms: \FrameMLP{} uses spatial mean pooling within frames, \AttnPool{} uses learned attention pooling within frames, and \LQCA{} applies cross-attention across frames. By comparing these architectures, we investigate whether the benefits of intermediate-feature routing depend on the choice of aggregation mechanism. \textbf{All three routers require as few as 1.1M trainable parameters and leave the pretrained Video-MLLM components frozen.} This contrasts with most existing approaches to improving temporal reasoning, which rely on costly, architecture-specific modifications such as introducing temporal attention modules~\cite{rasekh2025enhancing, kim2026map} or intervening on the projector~\cite{han2026tracing}. We validate {\tempura} on both temporally rich and temporally agnostic tasks, showing that it improves temporal reasoning while maintaining performance on general tasks. Our contributions are:
\begin{itemize}
  \item We propose {\tempura}, an interpretability-driven routing framework that, given an MLLM, identifies the layer with highest temporal information, and efficiently routes this information to the LLM decoder.
  \item {\tempura} requires only \green{1.1M} additional trainable parameters (approximately $0.013\%$ of the
$8.47$B-parameter \IVChat{} model)~\cite{wang2024internvideo2}, while keeping the pretrained visual encoder, connector, and decoder frozen.
  \item {\tempura} improves average accuracy across 8 video benchmarks by up to \green{8.2} percentage points on \IVChat{}, \green{5.1} points on \VCChat{}, and \green{3.1} points on \Qwen{}.
  \item We analyze layer selection and router capacity, and compare against token-selection and visual-summary as controlled baselines. Routing from the probe-selected layer beats final-layer routing by \green{24.4} points on \AoTPPB{}~\cite{psyphybench}. CLIP-based relay tokens~\cite{radford2021clip} lag {\tempura} by \red{29.2} points, showing that the MLLM’s own intermediate features contain rich temporal information that can be effectively leveraged.

\end{itemize}

%% file: sec/figure-latex/fig_aot.tex
\begin{figure}[t]
    \centering
    \includegraphics[width=0.8\linewidth]{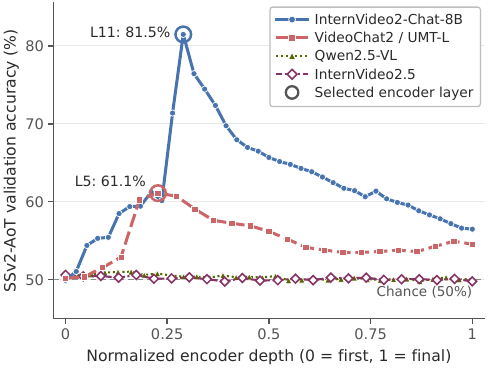}
    \caption{
        \textbf{Decoding temporal direction across layers of a visual encoder.}  Linear probes are trained on the Arrow-of-Time (AoT)~\cite{han2026tracing} task constructed from Something-Something-V2 (SSv2) videos~\cite{goyal2017something} and evaluated on the corresponding validation split. Video-centric encoders achieve their highest accuracy at intermediate layers, while frame-centric encoders remain near chance. Highlighted circles indicate the encoder layers selected for {\tempura}: \texttt{layer 11} for \IVChat{}~\cite{wang2024internvideo2} and \texttt{layer 5} for \VCChat{}~\cite{li2024mvbench}.%
    }
    \vspace{-0.2in}
    \label{fig:layerwise_aot_linear_probe}
\end{figure}

%% file: sec/2_related_work.tex
\section{Related Work}
\textbf{Temporal Reasoning in VLMs.}
Prior work has investigated the capabilities and limitations of Video-LLMs
in understanding temporal relationships within videos.
Benchmarks such as AoTBench~\cite{xue2026seeing},
AoT-PsyPhyBench~\cite{psyphybench},
Vinoground~\cite{zhang2024vinoground}, and
MotionBench~\cite{hong2025motionbench}
evaluate temporal directionality, event ordering, and fine-grained motion
understanding.
To address these limitations, prior work has explored architectural
adaptations for temporal modeling
(TG-Vid~\cite{hu2024enhancing}, STAVEQ2~\cite{rasekh2025enhancing}),
temporally supervised fine-tuning
(Tracing the Arrow of Time~\cite{han2026tracing}),
reinforcement learning
(ArrowRL~\cite{xue2026seeing}), and
training-free parameter merging
(MERIT~\cite{fu2026reasoning}).
In contrast, our work uses Arrow-of-Time probing to identify
vision-encoder layers with readily decodable temporal information
and trains lightweight routing modules to provide these representations
to the LLM alongside its native visual representations.

\noindent \textbf{Temporal Representations Across Encoder Layers.}
Layer-wise probing is a method utilized by previous studies to investigate how temporal and motion-related information is represented across different layers of the vision encoder~\cite{han2026tracing}.
Han et al.~\cite{han2026tracing} find that Arrow-of-Time information
can be more readily decoded from intermediate representations
than from final-layer representations in certain video encoders. Other research has applied layer-wise probing to investigate motion and physical information across model depth~\cite{joseph2026interpreting}. These studies help motivate investigating whether informative intermediate representations can provide complementary evidence for downstream tasks like temporal reasoning and general video understanding.

\noindent \textbf{Intermediate Visual Feature Routing.}
Prior work has explored intermediate visual features as an alternative
to relying exclusively on final-layer representations.
Cross-Layer Injection (CLI)~\cite{chen2026onecli} combines features
from multiple vision-encoder layers and adaptively injects them into
the language model.
Other methods like~\cite{shi2025slow,xu2024slotvlm} explore different
approaches to select, compress and represent visual information for
Video-LLMs with visual tokens. ForestPrune~\cite{ju2026forestprune} reduces visual-token redundancy through spatiotemporal token selection, whereas {\tempura} learns to construct additional relay tokens from intermediate encoder representations while preserving the native visual pathway.

A related line of work investigates selective computation across transformer depth. LayerDrop~\cite{Fan2020ReducingLayerdrop} uses structured dropout to enable inference with reduced transformer depth, while AdaInfer~\cite{adainfer} adaptively terminates LLM inference at intermediate layers. Other methods like Mixture-of-depths~\cite{raposo2024mixture} look at dynamically allocating computation to selected tokens across transformer layers. Unlike these approaches, {\tempura} does not skip transformer layers or reduce model depth. Instead, it uses probing to select temporally informative intermediate vision-encoder representations and routes them to the frozen language decoder alongside the native visual tokens.

%% file: sec/3_1_motivation.tex
\section{Approach} \label{sec:approach}
\subsection{Where Does Time Live in a Video-MLLM?} \label{sec:3.1}
We first examine where temporal-direction information is encoded across the visual encoder layers of pretrained Video-LLMs. We probe on the task of arrow of time (AoT)~\cite{han2026tracing}, \ie, distinguishing forward from reversed clips. We avoid VQA or action classification tasks since those can presumably be solved from a single static image~\cite{song2026video}, whereas AoT requires true temporal understanding. We compare the video-centric encoders of \IVChat{}~\cite{wang2024internvideo2} and VideoChat2-Mistral-7B~\cite{li2024mvbench}, which model interactions across frames, with the frame-centric backbones of Qwen2.5-VL~\cite{Qwen2_5_VL} and InternVideo2.5~\cite{wang2025internvideo2_5}, which process frames or short frame groups separately.

We sample $8$ frames per video. For each layer, we mean-pool the encoder's patch-token features over all spatial and temporal positions into a single clip-level representation and train a linear classifier on it to predict playback direction. Given mean pooling is order-invariant, we hypothesize that any directional information must be implicitly encoded in the token features themselves rather than recovered from their temporal order. We fix the probe architecture and training protocol across layers and compare validation accuracy.

Figure~\ref{fig:layerwise_aot_linear_probe} shows distinct patterns across encoder types. Probes on the frame-centric encoders stay near chance at every layer. For the video-centric encoders, \IVChat{} and \VCChat{}, probe accuracy peaks at intermediate layers and declines toward the final layer. This suggests that temporal direction is more strongly encoded in intermediate features than in the final-layer features passed to the native connectors. This motivates our choice of routing from the layer with the highest AoT probe accuracy to the LLM decoder for our video-centric models.

\noindent \textbf{Effect of probe architecture:} To examine whether the observations in Fig.~\ref{fig:layerwise_aot_linear_probe} depend on our original mean-pooled linear probing setup, we evaluate eight probing architectures using features from \IVChat{}, varying feature aggregation (mean or learned-query attention), prediction head (linear or MLP), and LayerNorm (see supplementary material). We train the probes on SSv2-AoT, following the protocol described in Fig.~\ref{fig:layerwise_aot_linear_probe}, and evaluate their transfer to AoT-PsyPhyBench~\cite{psyphybench}. Across all eight configurations, \texttt{layer 11} consistently outperforms \texttt{layer 38} on AoT-PsyPhyBench~\cite{psyphybench} by
\green{11.8--34.2} percentage points, demonstrating that the intermediate-layer advantage is agnostic to the probe architecture.

\noindent \textbf{Effect of the type of temporal task:} To test whether these temporally rich intermediate layers extend beyond the AoT task, we repeat the experiment on a different task: detecting whether a video's frames are shuffled. We use Something-Something-V2~\cite{goyal2017something} source videos and generate two examples: its eight frames in the original order, and the same frames randomly shuffled. On held-out test data, \texttt{layer 13} of \IVChat{} reaches $89.84\%$ accuracy, versus only $63.67\%$ at the final layer (\texttt{layer 38}). The prespecified AoT-selected \texttt{layer 11} reaches $91.02\%$, further supporting the AoT-based layer choice.

These experiments show that intermediate visual-encoder representations retain stronger temporal signal than final-layer ones, motivating the design of {\tempura}.

\noindent \textbf{A note on vision encoders:} We note from Fig.~\ref{fig:layerwise_aot_linear_probe} that frame-centric encoders remain near chance under our AoT probing protocol, motivating our focus on video-centric encoders for the primary experiments. Interestingly, our probing of the vision-only V-JEPA-2~\cite{assran2025vjepa2} encoder reveals a smaller decline in temporal-direction decodability, from $80.2\%$ at \texttt{layer 14} to $75.4\%$ at its final encoder output ($4.8$ percentage points). We restrict our analysis of V-JEPA-2~\cite{assran2025vjepa2} to its visual encoder, as no publicly available V-JEPA-2-based Video-MLLM checkpoint was available for evaluation. In contrast, \IVChat{} declines from $81.5\%$ at \texttt{layer 11} to $56.5\%$ at \texttt{layer 38}, a $25.0$ percentage-point decrease. While this does not establish that language alignment causes the decline, it suggests that temporal information is preserved differently across encoder architectures.

%% file: sec/3_2_method.tex
\subsection{Routing Intermediate Temporal Signal}
\label{sec:routing}
\input{sec/figure-latex/fig_main}
Given a pretrained Video-LLM, we aim to route temporally informative intermediate representations to its language decoder. Motivated by the probing results in Sec.~\ref{sec:3.1}, we introduce a lightweight router that maps intermediate visual features into $S$ {\relaytokens}.
These tokens augment the native visual input while the pretrained vision encoder, connector, and LLM remain frozen.

Formally, let $H^{(\ell)} = E^{(\ell)}(v)$ denote the features produced at layer $\ell$ of the vision encoder for a video $v$, and let $L$ denote the final encoder layer. The native connector $C$ maps the final-layer features to visual tokens. Let $R_{\theta}$ denote {\tempura}, which maps features from the selected intermediate layer $\ell^\star$:
\begin{equation}
    \begin{aligned}
        Z_{\text{native}} &= C\!\left(H^{(L)}\right), \\
        Z_{\text{temp}} &= R_{\theta}\!\left(H^{(\ell^\star)}\right),
    \end{aligned}
\end{equation}

$\theta$ denotes all trainable router parameters. We simply append $Z_{\text{temp}}$ to $Z_{\text{native}}$ and feed the combined sequence to the LLM with the textual prompt.

We explore three simple ways to learn $R_{\theta}$ as illustrated in Fig.~\ref{fig:tempura_routers}. We note that video-centric encoders retain spatial patch-token representations associated with individual frames, although these features incorporate cross-frame information through spatiotemporal attention. {\FrameMLP} averages patch features within each frame and projects each average into a visual token. Attention Pool ({\AttnPool}) is a variant of {\FrameMLP} where we learn attention weights to aggregate patch features within each frame. Learned Query Cross Attention ({\LQCA}) learns queries to combine patch features from all frames. We detail each variant below.

\noindent \textbf{Frame-Level MLP Routing.} Suppose each frame $f$ is divided into a set $P$ of patches before passing into the visual encoder. For each $p \in P$, let  $H_{f,p}^{(\ell^\star)}$ denote the visual feature extracted per patch. For each frame $f$, we average its $\lvert P\rvert$ patch features and apply a shared MLP $g_{\phi}$, defined as:
\begin{equation}
    h_f = \frac{1}{\lvert P\rvert}\sum_{p\in P}
    H_{f,p}^{(\ell^\star)},
    \qquad
    z_f = g_{\phi}(h_f).
\end{equation}
Here, $\phi$ denotes the parameters of the shared MLP $g_{\phi}$, which are a subset of the router parameters $\theta$.
Let $N$ denote the total number of frames sampled from the video. The resulting sequence $Z_{\text{temp}} = [z_1,\ldots,z_N]$ consist of the {\relaytokens} appended to the output of the connector. The MLP $g_{\phi}$ processes each frame independently.

\noindent \textbf{Attention Pooling Routing.}
Unlike {\FrameMLP} which uniformly averages spatial patch features, {\AttnPool} simply uses multi-head attention pooling to aggregate patch features within each frame.
Specifically, we use four learned queries ($M$) to attend to spatial patches such that these queries are shared across frames.
Each learned query attends to a distinct head-specific block of the layer-normalized, linearly projected patch features, while the original patch features serve as values.
Let $\alpha_{f,m,p}$ denote the softmax attention weight assigned by query $m$ to patch $p$ within frame $f$.
The attention-pooled representation for the frame $f$ now becomes:

\begin{equation}
\tilde h_f = \frac{1}{M}\sum_{m=1}^{M}\sum_{p\in P}\alpha_{f,m,p}H_{f,p}^{(\ell^\star)},
\label{eq:attnpool}
\end{equation}
The resulting representation is projected into the LLM embedding space through the same MLP architecture as {\FrameMLP}, producing one {\relaytoken} per frame. The queries are initialized to zero, yielding uniform attention weights at initialization.

\noindent \textbf{LQCA Routing.} Unlike \FrameMLP{} and \AttnPool{}, which aggregate patch features within each frame, \LQCA{} applies cross-attention directly to the full intermediate patch-token sequence without an initial frame-level pooling step. Let $H^{(\ell^\star)}$ denote the sequence of patch features $H_{f,p}^{(\ell^\star)}$ flattened across all frames and spatial positions, and let $Q_0=[q_1,\ldots,q_S]$ contain $S$ learned query vectors. We form attention queries and keys as

\begin{equation}
Q=Q_0W_Q,\qquad K_v=H^{(\ell^\star)}W_K.
\label{eq:lqca_qk}
\end{equation}

For each query, cross-attention computes a weighted sum of the original patch features:

\begin{equation}
U=\operatorname{softmax}\left(
\frac{QK_v^\top}{\sqrt{d}}
\right)H^{(\ell^\star)},
\label{eq:lqca_attn}
\end{equation}

where $d$ is the query/key dimension and the softmax is applied over the patch-token dimension. Each row $u_s$ of $U$, for $s=1,\ldots,S$, is a query-aggregated representation. The same projection MLP $g_\phi$ is applied independently to each query-aggregated representation, mapping it into the LLM embedding space and producing $Z_{\mathrm{temp}}=g_\phi(U)$. Thus, \LQCA{} routing offers the flexibility to let each query token attend to patches from any frame. Furthermore, for \LQCA{}, $S$ denotes the number of learned queries, each producing one relay token, and is independent of the number of input frames $N$. For \FrameMLP{} and \AttnPool{}, $S=N$ in the per-frame formulations described above, since each frame produces one relay token.

\noindent \textbf{Training Objective.} Given a video $v$, textual prompt $x$, and target response $y=(y_1,\ldots,y_T)$, we train the router by minimizing the next-token cross-entropy:
\begin{equation}
    \mathcal{L}_{\mathrm{CE}}
    = -\sum_{t=1}^{T}
    \log p_{\Theta,\theta}
    \!\left(y_t \mid y_{<t}, v, x\right).
\label{eq:6}
\end{equation}
Here, $y_{<t}$ denotes the preceding ground-truth response tokens, $\Theta$ denotes the frozen Video-LLM parameters, and $\theta$ denotes all trainable router parameters. We stress that \textit{we update only $\theta$, thus leaving the visual encoder, connector, and the LLM decoder frozen.}

\noindent \textbf{Motivation for different router choices:}
Prior work has reported differing conclusions on the importance of visual aggregation mechanisms, with learned resampling benefiting some video-LLMs while other studies find connector design to be of comparatively little importance
~\cite{zohar2025apollo,mckinzie2024mm1}. Moreover, Dense Connector demonstrates the value of leveraging intermediate visual representations through multiple connector designs~\cite{yao2024dense}. We therefore investigate whether the benefits of routing intermediate representations depend on a particular aggregation mechanism. By comparing simple frame-level averaging with learned spatial and video-wide attention, we examine if more expressive aggregation is necessary to exploit intermediate temporal evidence. Our experiments demonstrate that routing intermediate visual representations improves temporal reasoning across all three evaluated router architectures, highlighting that {\tempura} helps irrespective of the choice of router.

%% file: sec/figure-latex/fig_main.tex
\begin{figure}[t]
    \centering
    \includegraphics[width=\columnwidth]{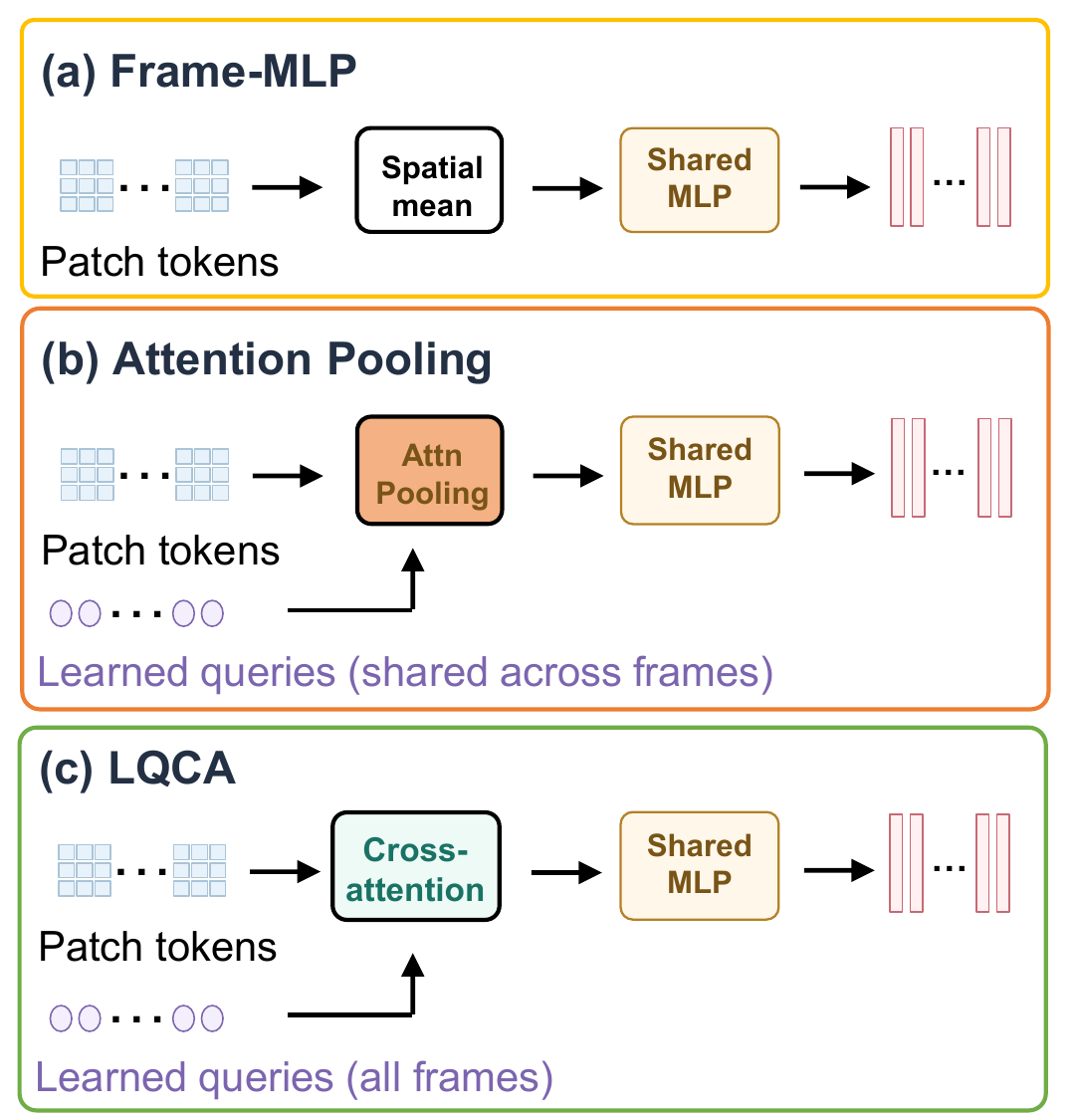}
    \caption{\textbf{TEMPURA routing architectures.}
    (a) \textbf{Frame-MLP} spatially averages patch features within each
    frame before applying a shared MLP.
    (b) \textbf{Attention Pooling} uses learned queries to aggregate patch features
    within each frame, followed by a shared MLP.
    (c) \textbf{LQCA} uses learned-query cross-attention to aggregate patch features across all frames before applying a shared MLP.
    All methods produce relay tokens for the frozen
    language decoder.
    }
    \label{fig:tempura_routers}
\end{figure}

%% file: sec/4_experiments.tex
\section{Experiments}
\subsection{Experimental Setup}\label{sec:4.1}
\noindent \textbf{Models:} Recall that our probing experiments reveal stronger temporal direction signals in the intermediate layers of video-centric encoders, while frame-centric encoders remain near chance under the same probing protocol (Figure~\ref{fig:layerwise_aot_linear_probe}). We therefore focus our primary experiments on two Video-MLLMs with video-centric encoders, namely \IVChat{}~\cite{wang2024internvideo2}, which uses a 39-block ViT-1B visual encoder~\cite{wang2024internvideo2} and \VCChat{}~\cite{li2024mvbench}. For the intermediate layer we utilize \texttt{layer 11} for \IVChat{} and \texttt{layer 5} for \VCChat{}, these layers were selected based on the layer-wise probing results presented in Sec.~\ref{sec:3.1}. We additionally evaluate \Qwen{}~\cite{Qwen2_5_VL}, which uses a frame-centric visual encoder, with \FrameMLP{} routing from a fixed intermediate layer (\texttt{layer 15}, approximately halfway through its $32$-block visual encoder), without probe-based layer selection, to investigate whether intermediate-feature routing also benefits frame-centric encoders. Following their default model configurations~\cite{wang2024internvideo2,li2024mvbench}, both \IVChat{} and \VCChat{} use eight input video frames, from which we produce eight relay tokens. For \Qwen{}, we use eight input frames and four relay tokens, with \FrameMLP{} producing one token per two-frame temporal group formed by the visual encoder's temporal patch embedding. The pretrained visual encoder, native connector, and language decoder remain frozen. For additional context, we evaluate three off-the-shelf Video-MLLMs in a zero-shot setting: Qwen3-VL-8B-Instruct~\cite{bai2025qwen3vl}, VideoLLaMA3-7B~\cite{zhang2025videollama3}, and LLaVA-OneVision-2-8B~\cite{an2026llavaonevideo2}.

\noindent \textbf{Training details:} We train {\tempura} on a temporally-diverse supervision mixture, consisting of approximately $495K$ training samples capturing tasks like the Arrow-of-Time (AoT) recognition, action recognition, chirality, event ordering, motion reasoning, temporal grounding, and video question answering. The mixture draws on Something-Something V2~\cite{goyal2017something}, Charades~\cite{sigurdsson2016hollywood}, STAR~\cite{wu2021star}, NExT-QA~\cite{xiao2021nextqa}, and CLEVRER~\cite{yi2020clevrer}. We empirically find that training on temporally diverse data benefits {\tempura} on broader video-understanding benchmarks, with additional results provided in the supplementary material.

\noindent \textbf{Benchmarks:}
We evaluate on eight benchmarks. AoT-PsyPhyBench~\cite{psyphybench} measures the ability to distinguish between forward and backward video playback, for which we report clip-level accuracy. We select the remaining seven benchmarks from among the strongest temporal benchmarks identified by Video-Index~\cite{song2026video} for their resistance to shortcut-based attacks: VCR-Bench-MC~\cite{qi2025vcr}, TVBench~\cite{tvbench}, PhysicalAI~\cite{zhou2026pai}, TOMATO~\cite{shangguan2025tomato}, MotionBench~\cite{hong2025motionbench}, AoTBench~\cite{xue2026seeing}, and Vinoground~\cite{zhang2024vinoground}.
For VCR-Bench-MC~\cite{qi2025vcr}, we evaluate only the multiple-choice questions. For AoTBench~\cite{xue2026seeing}, we report video-to-text (V2T) paired accuracy. For TVBench~\cite{tvbench}, we exclude the Action Antonym task, whose videos require separate authorization. Further evaluation details are provided in the supplementary material.
These benchmarks cover physical reasoning, motion, event ordering, and temporal relationships. We report the corresponding benchmark accuracy metrics and define \textbf{Avg-8} as the unweighted mean across all eight benchmarks. We compare our routing configurations against their corresponding frozen Video-LLM baselines under the same evaluation protocol.

\subsection{Main Results}

\input{sec/tables/expt_analysis_tb1}
\noindent \textbf{{\tempura} improves temporal direction recognition.} As shown in~\cref{tab:main_results}, all three intermediate-feature routing methods substantially outperform the native \IVChat{} model on AoT-PsyPhyBench~\cite{psyphybench}. At approximately \green{\textbf{1M}} trainable parameters, \LQCA{} achieves the largest improvement among methods trained with the standard supervision mixture, outperforming the native model by \green{37.2} percentage points. At similar parameter budgets, \LQCA{} outperforms \FrameMLP{} and \AttnPool{} on AoT-PsyPhyBench by \green{10.6} and \green{1.5} percentage points, respectively. With additional directional supervision, \AttnPool{} achieves a \green{39.7} percentage-point improvement over the native model. Overall, these results demonstrate that routing intermediate visual representations to a frozen language decoder can substantially improve temporal-direction recognition.

\noindent \textbf{{\tempura} boosts performance over 8 benchmarks:} Beyond temporal-direction recognition, \cref{tab:main_results} evaluates our routing methods across the full eight-benchmark suite (Avg-8). At approximately \green{1M} trainable parameters, all three routing approaches improve upon the native \IVChat{} model, with \FrameMLP{}, \LQCA{}, and \AttnPool{} improving Avg-8 by \green{6.9}, \green{7.9}, and \green{8.2} percentage points, respectively. Beyond AoT-PsyPhyBench~\cite{psyphybench}, \LQCA{} (\texttt{layer 11}, $4.26$M) improves performance on six of the remaining seven benchmarks, with the largest gains on AoTBench (\green{+7.6} points), PhysicalAI (\green{+6.4} points), and Vinoground (\green{+5.8} points). With additional directional supervision, \AttnPool{} achieves the largest Avg-8 improvement among our routing configurations (\green{+9.0} points). These results suggest that routing intermediate visual representations can benefit multiple video-understanding tasks beyond temporal-direction recognition.

\noindent \textbf{Boosts persist across MLLM backbones: }To evaluate {\tempura} applicability across Video-LLM backbones, we additionally evaluate \VCChat{}~\cite{li2024mvbench} using the probe-selected encoder \texttt{layer 5}, and \Qwen{}~\cite{Qwen2_5_VL} using the fixed intermediate \texttt{layer 15}, as shown in~\cref{tab:main_results}. On \VCChat{}, \FrameMLP{} improves AoT-PsyPhyBench~\cite{psyphybench} by \green{18.3} percentage points and Avg-8 by \green{5.1} points over the frozen native model, while \LQCA{} achieves smaller improvements on both metrics. On \Qwen{}, \FrameMLP{} improves AoT-PsyPhyBench~\cite{psyphybench} by \green{9.55} percentage points and Avg-8 by \green{3.05} points, with improvements on six of the eight benchmarks. These results suggest that intermediate-feature routing can benefit Video-LLMs with both video-centric and frame-centric visual encoders, although the effectiveness of each routing architecture varies across models.

\noindent \textbf{Comparison with Alternative Temporal-Reasoning Approaches.}
Existing temporal-reasoning methods like STAVEQ2~\cite{rasekh2025enhancing}, Tracing the Arrow of Time~\cite{han2026tracing},
and ArrowRL~\cite{xue2026seeing} improve temporal understanding through encoder-side temporal modeling, projector redesign and decoder adaptation, and reinforcement-learning-based post-training, respectively. However, differences in model configurations, training regimes, and evaluation protocols preclude direct quantitative comparisons with their published results. To provide a controlled alternative, we compare {\tempura} with LoRA~\cite{hu2022lora} applied to the decoder using the same backbone, training mixture, and evaluation protocol. Unlike LoRA, which introduces trainable adapters within the language decoder, {\tempura} preserves the pretrained Video-LLM and trains only a lightweight router. At approximately $1$M trainable parameters, \LQCA{} achieves \green{38.15\%} Avg-8 compared with $35.64\%$ for LoRA. At approximately $4$M parameters, their Avg-8 scores are comparable (\green{37.55\%} versus $37.44\%$). These results demonstrate that {\tempura} can outperform LoRA at a comparable parameter budget without introducing trainable adapters within the language decoder, while remaining competitive at higher parameter budgets. Further details can be found in the supplementary material.

\input{sec/4_expts_analysis}

%% file: sec/tables/expt_analysis_tb1.tex
\begin{table*}[t]
    \centering
    \caption{\textbf{Main results on temporal reasoning and video understanding}. All benchmark scores are accuracy (\%), with higher being better; \textbf{Avg-8} is the unweighted mean over the eight benchmarks. \textbf{Add. Params.} counts additional trainable parameters in the routing module (in millions), not total backbone parameters. All \IVChat{} {\tempura} rows use intermediate encoder \texttt{layer 11} (L11), while \VCChat{} {\tempura} uses \texttt{layer 5} (L5). For \Qwen{}, \FrameMLP{} uses a fixed intermediate layer (\texttt{layer 15}, L15) and produces four relay tokens from eight input frames. The augmented AttnPool setting uses additional directional augmentation (Aug.). The pretrained visual encoder, native connector, and language decoder remain frozen.}

    \label{tab:main_results}
    \resizebox{\textwidth}{!}{%
    \begin{tabular}{lcrrrrrrrrr}
        \toprule
        \textbf{Model / Method} & \textbf{Add. Params (M) } & \textbf{AoT-PPB} & \textbf{VCR-MC} & \textbf{TVB} & \textbf{PhysAI} & \textbf{TOMATO} & \textbf{Motion} & \textbf{AoTBench} & \textbf{Vino} & \textbf{Avg-8} \\
        \midrule
        \rowcolor{zeroshotrow}
        \multicolumn{11}{l}{\textit{Off-the-shelf Video-MLLMs (zero-shot)}} \\
        \rowcolor{zeroshotrow}
        Qwen3-VL-8B-Instruct        & -- & \textbf{50.25} & 48.63 & \textbf{53.09} & 53.29 & \textbf{33.49} & \textbf{59.73} & 35.64 & 40.00 & 46.77 \\
        \rowcolor{zeroshotrow}
        VideoLLaMA3-7B             & -- & 50.00 & 46.67 & 45.95 & 50.41 & 28.23 & 57.42 & 29.82 & 43.80 & 44.04 \\
        \rowcolor{zeroshotrow}
        LLaVA-OneVision-2-8B       & -- & 47.74 & \textbf{49.22} & 51.76 & \textbf{56.18} & 32.82 & 58.84 & \textbf{40.26} & \textbf{50.20} & \textbf{48.38} \\
        \midrule
        \multicolumn{11}{l}{\textit{\IVChat{}}} \\
        Native (frozen)            & 0.00 & 48.49 & 30.98 & 32.24 & 37.15 & 26.82 & 35.61 & 7.53 & 23.00 & 30.23 \\
        \midrule
        \rowcolor{onemrow}
        \multicolumn{11}{l}{\textit{Approximately $1$M trainable parameters}} \\
        \rowcolor{onemrow}
        \quad + Frame-MLP          & 1.06 & 75.13 & 33.73 & 36.73 & \textbf{43.16} & 24.19 & \textbf{40.29} & 14.96 & 28.60 & 37.10 \\
        \rowcolor{onemrow}
        \quad + LQCA               & 1.09 & \textbf{85.68} & 34.51 & \textbf{37.08} & 39.21 & 26.68 & 38.97 & \textbf{15.46} & 27.60 & 38.15 \\
        \rowcolor{onemrow}
        \quad + AttnPool           & 1.08 & 84.20 & \textbf{35.29} & 36.90 & 42.26 & \textbf{27.76} & 36.64 & 13.96 & \textbf{30.00} & \textbf{38.38} \\
        \midrule
        \rowcolor{fourmrow}
        \multicolumn{11}{l}{\textit{Approximately $4$M trainable parameters}} \\
        \rowcolor{fourmrow}
        \quad + Frame-MLP          & 4.23 & \textbf{78.14} & \textbf{34.51} & 36.47 & 38.96 & \textbf{27.22} & \textbf{40.19} & 9.94 & 28.40 & 36.73 \\
        \rowcolor{fourmrow}
        \quad + LQCA               & 4.26 & 76.13 & 33.92 & \textbf{37.00} & \textbf{43.57} & 25.61 & 40.17 & \textbf{15.16} & \textbf{28.80} & \textbf{37.55} \\
        \midrule
        \rowcolor{elevenrow}
        \multicolumn{11}{l}{\textit{Approximately 11M trainable parameters}} \\
        \rowcolor{elevenrow}
        \quad + Frame-MLP & 11.28 & 81.41 & \textbf{36.86} & 34.82 & 40.36 & 25.13 & 38.25 & \textbf{14.06} & 27.80 & 37.34 \\
        \rowcolor{elevenrow}
        \quad + LQCA & 11.31 & \textbf{87.94} & 34.90 & 34.58 & \textbf{40.69} & \textbf{26.28} & \textbf{39.35} & 9.54 & \textbf{29.40} & \textbf{37.84} \\
        \midrule
        \multicolumn{11}{l}{\textit{Additional directional augmentation}} \\
        \quad + AttnPool + Aug.    & 1.08 & \textbf{88.20} & 33.73 & 38.03 & 42.01 & 27.36 & 38.97 & 13.76 & 32.00 & \textbf{39.26} \\
        \midrule
        \multicolumn{11}{l}{\textit{VideoChat2-Mistral-7B}} \\
        Native (frozen) & 0.00 & 48.49 & 37.45 & 35.69 & 39.62 & 25.20 & \textbf{41.84} & 2.31 & 29.20 & 32.48 \\
        \quad + Frame-MLP & 3.94 & \textbf{66.83} & \textbf{37.84} & \textbf{40.22} & \textbf{44.23} & \textbf{26.48} & 41.44 & \textbf{12.55} & \textbf{31.00} & \textbf{37.58} \\
        \quad + LQCA & 3.97 & 52.26 & 36.47 & 39.67 & 41.02 & 26.42 & 40.00 & 10.74 & 28.40 & 34.37 \\

        \midrule
        \multicolumn{10}{l}{\textit{Qwen2.5-VL-7B}} \\
        \quad Native (frozen)
        & 0.00 & 47.74 & \textbf{43.92} & 43.05 & 46.87 & 20.22 & \textbf{50.47} & 14.86 & 27.40 & 36.82 \\
        \quad + Frame-MLP (L15) & 3.74 & \textbf{57.29} & 42.55 & \textbf{43.22} & \textbf{48.76} & \textbf{24.93} & 48.53 & \textbf{19.88} & \textbf{33.80} & \textbf{39.87} \\

        \bottomrule

    \end{tabular}%
    }
\end{table*}

%% file: sec/4_expts_analysis.tex
\subsection{Analysis}
\input{sec/tables/expt_forest_prune_token_pruning}
\label{sec:4.3}
\noindent \textbf{Is Learned Aggregation Better Than Token Selection?}
Our routing methods construct additional visual representations from intermediate encoder features. An alternative approach is to select the most informative existing intermediate visual tokens using a token selection
method rather than constructing new representations from them. Comparing token selection against our \FrameMLP{} and \LQCA{} helps us investigate whether performance improvements arise from providing the LLM with additional intermediate evidence or from how the router extracts and transforms the evidence. To investigate this, we adapt ForestPrune~\cite{ju2026forestprune}, originally proposed for token pruning, to select eight intermediate visual tokens from \texttt{layer 11}, which are subsequently projected into the language decoder's embedding space using a trainable Frame-MLP projector. We compare this approach against our \FrameMLP{} and \LQCA{} routers at approximately $11$M trainable parameters, as shown in~\cref{tab:forestprune}. On AoT-PsyPhyBench~\cite{psyphybench}, \FrameMLP{} and \LQCA{} outperform ForestPrune by \green{3.0} and \green{9.6} percentage points, respectively. On Avg-8, \LQCA{} and ForestPrune achieve comparable performance, with a difference of only \green{0.15} percentage points, while ForestPrune outperforms \FrameMLP{} by $0.35$ points. Despite these differences, ForestPrune still outperforms the native \IVChat{} model by $29.9$ percentage points on AoT-PsyPhyBench~\cite{psyphybench}. These results suggest that learned aggregation of intermediate visual features is more effective for temporal-direction recognition in our setting, while token selection remains competitive on the overall benchmark suite.

\input{sec/tables/expt_routing_layers}
\noindent \textbf{Does choosing the right layer to route matter?: Causal Criticality of the task-sensitive layer}
Our layer-wise analysis (\cref{fig:layerwise_aot_linear_probe}) shows that temporal-direction information is most readily decodable at \texttt{layer 11} and becomes less accessible toward the final encoder layer, \texttt{layer 38}. We further compare routing from \texttt{layer 5}, \texttt{layer 11}, and \texttt{layer 38} using \LQCA{}, keeping the routing architecture, number of evidence tokens, and training protocol fixed. From ~\cref{tab:routing_layers}, note that routing from \texttt{layer 11} outperforms \texttt{layer 38} by \green{24.4} percentage points on AoT-PsyPhyBench~\cite{psyphybench} and \green{4.5} points on Avg-8. \texttt{layer 11} also outperforms L5 by \green{3.8} points on AoT-PsyPhyBench~\cite{psyphybench}. These results justify our choice of
routing probe-selected intermediate representations.

\noindent \textbf{Do we need to \textit{learn} the relay tokens?}
An important question is whether the improvements from our routing methods arise simply from providing the decoder with eight additional visual tokens. Or are the intermediate visual representations used to construct them carry crucial, temporally-informative features? To investigate this, we use features extracted from a frozen CLIP ViT-L/$14$~\cite{radford2021clip} encoder in place of the intermediate \IVChat{} features as input to \FrameMLP{}. We spatially average the final-layer CLIP patch features of each of the eight video frames to obtain one feature vector per frame. A shared, parameter-matched MLP then projects each frame-level feature into a relay token, producing eight additional visual tokens. Both configurations are trained using the same training data
with approximately $4.2$M trainable parameters. Compared with the CLIP-based control, \FrameMLP{} improves AoT-PsyPhyBench~\cite{psyphybench} accuracy by \green{29.2} percentage points and Avg-8 by \green{3.4} points. These results suggest that generic visual-summary tokens can support broader video understanding, but intermediate video-encoder features provide more effective evidence for temporal-direction recognition.

\input{sec/figure-latex/fig_router_capacity}

\noindent \textbf{Effect of higher capacity routers}
We vary the trainable parameters from approximately $1$M to $11$M while keeping the routing layer (\texttt{layer 11}), number of relay tokens, and
training mixture fixed. As shown in~\cref{fig:router_capacity}, Avg-8 performance remains relatively stable across the tested parameter budgets, varying by approximately \green{0.6} percentage points within each router architecture. \LQCA{} consistently outperforms
\FrameMLP{} across all three parameter budgets. These results suggest that increasing router capacity does not consistently improve average performance across the eight benchmarks.

\input{sec/tables/expt_relay_token_ablation}
\noindent \textbf{Effect of the number of relay tokens} We vary the number of \LQCA{} queries (and thus relay tokens) over $S \in \{1, 2, 4, 8, 16, 32\}$ while keeping the routing layer, training mixture, and backbone fixed. As shown in~\cref{tab:relay_token_count}, increasing the number of tokens does not consistently improve performance. While $S=16$ achieves the highest AoT-PsyPhyBench~\cite{psyphybench} accuracy (\green{87.44\%}) and Avg-8 (\green{38.24\%}), $S=8$ achieves the highest Other 7 (Avg.) accuracy (\green{32.03\%}) without AoT-PsyPhyBench~\cite{psyphybench}. These findings suggest that the optimal number of relay tokens depends on the evaluation task rather than following a more is better trend. We use eight relay tokens as our default to maintain a consistent token budget across all routers.

\noindent \textbf{Do Relay Tokens Causally Influence Temporal Predictions?}
\label{sec:4.7}
Inspired by causal activation-patching methods~\cite{zhang2024towards}, we \textit{swap} the eight relay tokens between forward and reversed videos while keeping the native visual tokens and decoder unchanged. For \LQCA{}, accuracy drops from $85.68\%$ to $13.82\%$ (\red{71.86} percentage points), while \FrameMLP{} drops from $75.13\%$ to $22.61\%$ (\red{52.52} percentage points)
Interestingly, swapping relay tokens from \textit{unrelated} but videos playing in the \textit{same direction} largely preserves accuracy, whereas opposite-direction swaps substantially degrade performance. This result suggests that the decoder causally relies on the relay tokens for temporal information.

%% file: sec/tables/expt_forest_prune_token_pruning.tex
\begin{table}[t]
\centering
\caption{\textbf{Token selection vs. learned aggregation.}
Comparison of ForestPrune~\cite{ju2026forestprune} with {\tempura}'s \FrameMLP{} and \LQCA{} using intermediate features from \texttt{layer 11}. \textbf{Add. Params.} denotes additional trainable parameters (in millions), excluding the frozen Video-MLLM backbone. All methods use eight additional visual tokens.}
\label{tab:forestprune}
\resizebox{\columnwidth}{!}{%
\begin{tabular}{lccc}
\toprule
\textbf{Method} &
\textbf{Add. Params. (M)} &
\textbf{AoT-PPB} &
\textbf{Avg-8} \\
\midrule
Frame-MLP   & 11.28 & 81.41 & 37.34 \\
LQCA        & 11.31 & \textbf{87.94} & \textbf{37.84} \\
ForestPrune + Frame-MLP & 11.28 & 78.39 & 37.69 \\
\bottomrule
\end{tabular}%
}
\end{table}

%% file: sec/tables/expt_routing_layers.tex
\begin{table}[t]
\centering
\caption{\textbf{Effect of routing layer selection}
LQCA results from using probing-based encoder layers (L11) v/s random layers, with
the same training data and  $\sim 4.26$M trainable parameters.}
\label{tab:routing_layers}
\begin{tabular}{lcc}
\toprule
Routing Layer & AoT-PPB & Avg-8 \\
\midrule
L5 (early) & 72.36 & 36.16 \\
L11 (selected) & \textbf{76.13} & \textbf{37.55} \\
L38 (final) & 51.76 & 33.01 \\
\bottomrule
\end{tabular}
\end{table}

%% file: sec/figure-latex/fig_router_capacity.tex
\begin{figure}[t]
    \centering
    \includegraphics[width=0.85\columnwidth]{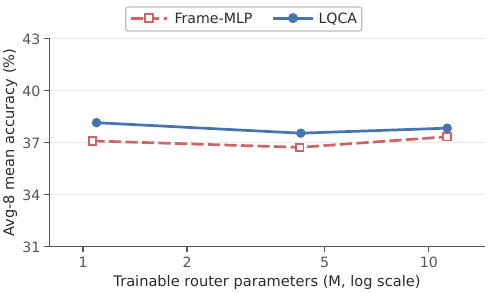}
    \caption{\textbf{Effect of router capacity.}
    Avg-8 accuracy for \FrameMLP{} and \LQCA{} across three parameter budgets. All configurations use the same training data, eight relay tokens, and intermediate encoder \texttt{layer 11}.}

    \label{fig:router_capacity}
\end{figure}

%% file: sec/tables/expt_relay_token_ablation.tex
\begin{table}[t]
\centering
\footnotesize
\caption{\textbf{Effect of the number of relay tokens.}
We vary the number of relay tokens in \LQCA{} while keeping the routing layer, training mixture, and frozen \IVChat{} backbone fixed. Other 7 (Avg.) denotes the unweighted mean accuracy across the seven benchmarks excluding AoT-PsyPhyBench~\cite{psyphybench}, while Avg-8 includes all eight benchmarks.
All scores are percentages.}
\label{tab:relay_token_count}
\resizebox{\columnwidth}{!}{%
\begin{tabular}{rcccc}
\toprule
$S$ & Params. (M) & AoT-PPB & Other 7 (Avg.) & Avg-8 \\
\midrule
1  & 4.24 & 81.66 & 29.46 & 35.99 \\
2  & 4.24 & 82.41 & 31.67 & 38.01 \\
4  & 4.25 & 79.65 & 31.51 & 37.53 \\
8  & 4.26 & 76.13 & \textbf{32.03} & 37.55 \\
16 & 4.30 & \textbf{87.44} & 31.22 & \textbf{38.24} \\
32 & 4.36 & 82.66 & 30.85 & 37.32 \\
\bottomrule
\end{tabular}%
}
\end{table}

%% file: sec/5_conclusion.tex
\section{Conclusion}
In this work, we introduce {\tempura}, a lightweight framework that routes intermediate visual representations to a frozen language decoder through a small number of relay tokens. Across three evaluated routing architectures and three Video-MLLM backbones, {\tempura} improves temporal reasoning and broader video understanding while training as few as $1.1$M parameters and keeping the pretrained components frozen. Our primary experiments focus on Video-MLLMs with video-centric encoders, while additional results on a frame-centric encoder suggest that {\tempura} can generalize beyond video-centric architectures. Future work should investigate \textit{why} deeper layers lose temporal information, and pursue more fundamental ways to enrich the spatio-temporal representations in MLLMs. Gains vary across benchmarks and router configurations, suggesting the best routing strategy depends on both task and architecture. This includes developing a more holistic routing approach and evaluating {\tempura} on long-form video benchmarks.

%% file: sec/X_suppl.tex
\clearpage

\input{sec/supp_table_of_contents}
\clearpage

\setcounter{page}{1}
\renewcommand{\thepage}{S\arabic{page}}

\onecolumn

\input{sec/supp_content/implementation_details}
\clearpage

\input{sec/supp_content/training_supervision_baseline_comparisons}
\clearpage
\input{sec/supp_content/additional_exp_ablations}
\clearpage
\input{sec/supp_content/mechanist_analysis}

\clearpage
\input{sec/supp_content/qualitative_examples}

%% file: sec/supp_table_of_contents.tex
\thispagestyle{empty}
\clearpage
\onecolumn

\appendix

\addtocontents{toc}{\protect\setcounter{tocdepth}{2}}
\setcounter{table}{4}
\setcounter{figure}{4}
\setcounter{equation}{6}

\begin{center}
    {\Large\bfseries
    \papericon\quad
    TEMPURA: TEMPoral Understanding via Rerouting of
    Activations to Deeper Layers in Video MLLMs
    \par}

    \vspace{0.5em}

    {\large\bfseries Supplementary Material\par}
\end{center}

\tableofcontents

\twocolumn


%% file: sec/supp_content/implementation_details.tex
\section{Experimental Details and Protocols}
\label{sec:linear_probing_sec_supp}
\subsection{Arrow-of-Time probing.}
For the \IVChat{} probing experiments in Fig.~2, we sample eight frames per video and train an independent linear classifier on globally mean-pooled patch-token features from each encoder layer. We use $168,913$ SSv2-AoT training examples, with each source
video assigned either its forward or reversed playback direction, and $24,777$ validation clips. Probes are trained for one epoch using AdamW with a learning rate of $10^{-4}$, weight decay of $10^{-4}$, and random seed $0$. We report validation accuracy from the final
probe checkpoints.

\paragraph{Frame-shuffling experiment.}
For the frame-shuffling experiment in Sec.~3.1, we use source-video-disjoint training, validation, and test splits of $512$, $128$, and $128$ SSv2 videos, respectively. Each video provides an example with eight frames in their original order and a corresponding example with the frames randomly shuffled. For each of the $39$ encoder blocks, we train an independent linear classifier on globally mean-pooled patch features. On the test split, layer $13$ achieves $89.84\%$ accuracy compared with $63.67\%$ at the final layer (\texttt{layer 38}), a difference of \green{26.17} percentage points. The AoT-selected \texttt{layer 11} achieves $91.02\%$.

\subsection{Router Training and Checkpoint Selection}
\paragraph{Training setup.}

We conduct experiments using \IVChat{}, \VCChat{} and \Qwen{}. For the first two backbones, we extract intermediate visual
features from \texttt{layer 11} and \texttt{layer 5}, respectively, selected using the layer-wise probing results in Sec.3.1. For \Qwen{}, we instead use a fixed intermediate layer (\texttt{layer 15}, zero-indexed), without probe-based selection. All pretrained visual encoders, native connectors, and language decoders remain frozen.

All configurations process eight input video frames. For \IVChat{} and \VCChat{}, \FrameMLP{} and \AttnPool{} produce one relay token per frame, while \LQCA{} produces eight relay tokens using eight learned queries. For \Qwen{}, the visual encoder groups the eight frames into four two-frame temporal patches. \FrameMLP{} spatially pools each temporal group and produces four relay tokens. The resulting relay tokens are appended to the native visual tokens before entering the frozen language decoder.

\paragraph{Optimization.}
We optimize the router parameters using AdamW with $\beta_1=0.9$, $\beta_2=0.999$, $\epsilon=10^{-8}$, and weight decay $0.02$. Gradients are clipped to a maximum global norm of $1.0$. Training uses four GPUs with a per-device batch size of one and no gradient accumulation, yielding an effective global batch size of four.

Unless otherwise specified, experiments use the temporally diverse supervision mixture described in Sec.4.1, containing $494,576$ training examples drawn from approximately $318$K distinct examples. Each configuration is trained for one pass over this sampling schedule, corresponding to $123,644$ optimizer steps, using random seed $42$. Architecture-specific learning rates and warmup schedules are provided in Table~\ref{tab:router_training_settings}.

\paragraph{Checkpoint selection.}
To maintain a consistent evaluation protocol across routing architectures, we use the final training checkpoint (step $123,644$) for \FrameMLP{}, \LQCA{}, and \AttnPool{}, including the directionally augmented \AttnPool{} configuration. No final evaluation benchmark is used for checkpoint selection.

\input{sec/tables/expt_router_configs_supp}

\subsection{Evaluation Datasets and Protocols}
\label{sec:eval_protocols}

We evaluate {\tempura} on eight benchmarks covering temporal direction recognition, event ordering, motion reasoning, physical  understanding, and broader video question answering. Table~\ref{tab:eval_protocols} summarizes the evaluated subsets, sample counts, and scoring protocols corresponding to the results in Table 1.

\input{sec/tables/supp_dataset_details}

\paragraph{Evaluation subsets.}
For AoT-PsyPhyBench~\cite{psyphybench}, we evaluate $199$ of the $212$ original source videos, yielding 398 forward and reversed clips. The $13$ omitted source videos were excluded under a file-availability-based selection rule fixed before model training. For VCR-Bench~\cite{qi2025vcr}, we evaluate the $510$ multiple-choice questions and exclude the $524$ open-ended questions. For TVBench~\cite{tvbench}, we evaluate nine of the ten tasks, excluding Action Antonym because its NTU RGB+D videos require separate dataset access. For MotionBench~\cite{hong2025motionbench}, we use the $4,018$-question development split, as the test labels are not publicly available. PhysicalAI~\cite{zhou2026pai} and TOMATO~\cite{shangguan2025tomato} use their complete evaluation sets.

\paragraph{Training--evaluation overlap.}
We verify that there is no source-video overlap between our training and evaluation sets wherever source-video
identifiers are available.

\paragraph{Pair-based evaluation.}
For AoTBench~\cite{xue2026seeing}, we report video-to-text (V2T) paired accuracy over $996$ forward/reverse video pairs ($1,992$ questions). A pair is counted as correct only when both playback directions are correctly matched to their corresponding captions.

For Vinoground~\cite{zhang2024vinoground}, we report the Text score over $500$ video pairs, requiring both text-selection questions associated with each pair to be correct. The Video and Group scores are not included in Table 1 due to the Video and Group tasks using concatenated clips that may be undersampled with eight frames.

\paragraph{Scoring and aggregation.}
For the in-house evaluations, we sample eight frames per video and use the same benchmark-specific scoring protocol across the compared configurations. Unparseable responses are counted as incorrect rather than removed from the evaluation denominator. TVBench~\cite{tvbench} reports the unweighted mean of its nine task accuracies, whereas AoTBench~\cite{xue2026seeing} and Vinoground~\cite{zhang2024vinoground} use the pair-based metrics described above. Finally, Avg-8 is the unweighted arithmetic mean of the eight reported benchmark scores.

\subsection{Output parsing issues and our workarounds}
\paragraph{Generation and parsing.}
We use deterministic, rule-based parsers to convert generated responses into predictions, adopting evaluation components from \texttt{lmms-eval} (v0.7.2) with benchmark-specific modifications where necessary. Table~\ref{tab:parsers} summarizes the generation limits and parsing procedures used for our \IVChat{} and \VCChat{} evaluations. For TVBench and PhysicalAI, we retain the standard \texttt{lmms-eval} parsers, while for MotionBench, we disable the final fallback that extracts an arbitrary option character from the response. For VCR-Bench-MC, TOMATO, AoTBench, and Vinoground, we use a deterministic explicit-answer extractor that recognizes leading option letters, explicit answer phrases, and exact option-text matches while rejecting ambiguous or conflicting responses. TOMATO additionally supports structured answer formats. For AoT-PsyPhyBench~\cite{psyphybench}, we require exactly one of the words ``forward'' or ``backward'' to appear in the generated response.

\paragraph{Failure handling and evaluation consistency.}
Unparseable or empty responses, video-decoding failures, and generation errors are counted as incorrect and remain in the evaluation denominator. For pair-based metrics, including AoTBench video-to-text paired accuracy and the Vinoground Text score, both associated responses must be correctly parsed and match their ground-truth answers. Within each evaluated backbone, the native model and its adaptation variants use the same benchmark-specific parsing and scoring procedures.

\input{sec/tables/supp_output_parsing}

%% file: sec/tables/expt_router_configs_supp.tex
\begin{table*}[t]
\centering
\small
\setlength{\tabcolsep}{5pt}
\begin{tabular}{llrccrcc}
\toprule
Backbone & Router & Params. (M) &
LR & Warmup & MLP Hidden & Q/K Dim. & Dropout \\
\midrule
InternVideo2-Chat & Frame-MLP & 1.06 &
$10^{-4}$ & 0 & 192 & -- & 0.0 \\
InternVideo2-Chat & LQCA & 1.09 &
$2\times10^{-4}$ & 3709 & 128 & 64 & 0.1 \\
InternVideo2-Chat & AttnPool & 1.08 &
$10^{-4}$ & 0 & 128 & 256 & 0.0 \\

InternVideo2-Chat & Frame-MLP & 4.23 &
$10^{-4}$ & 0 & 768 & -- & 0.0 \\
InternVideo2-Chat & LQCA & 4.26 &
$2\times10^{-4}$ & 3709 & 512 & 256 & 0.1 \\

\midrule
VideoChat2-Mistral & Frame-MLP & 3.94 &
$10^{-4}$ & 0 & 768 & -- & 0.0 \\
VideoChat2-Mistral & LQCA & 3.97 &
$2\times10^{-4}$ & 3709 & 512 & 256 & 0.1 \\
\midrule
Qwen2.5-VL-7B & Frame-MLP & 3.74 &
$10^{-4}$ & 0 & 768 & -- & 0.0 \\
\bottomrule
\end{tabular}

\caption{\textbf{Router configurations and training
hyperparameters}. Params. denotes additional trainable
parameters. MLP Hidden denotes the projection MLP
hidden dimension, and Q/K Dim. denotes the total
query/key projection dimension. \LQCA{} uses eight
learned queries, while \AttnPool{} uses four queries
shared across frames.}

\label{tab:router_training_settings}
\end{table*}

%% file: sec/tables/supp_dataset_details.tex
\begin{table*}[t]
\centering
\caption{\textbf{Evaluation datasets and protocols.}
We report the number of source videos and questions contributing
to each benchmark score in Table 1.
Video counts are distinct within each benchmark.
AoTBench and Vinoground use pair-based metrics, while TVBench
reports a macro-average over nine tasks.}
\label{tab:eval_protocols}
\small
\setlength{\tabcolsep}{4pt}
\begin{tabular}{@{}lrrp{0.22\textwidth}p{0.28\textwidth}@{}}
\toprule
Benchmark & Videos & Questions & Reported Metric & Subset / Exclusions \\
\midrule
AoT-PsyPhyBench
& 199 & 398
& Clip accuracy (398)
& Following the official dataset instructions  \\

VCR-Bench-MC
& 449 & 510
& Micro accuracy (510)
& Multiple-choice only; 524 open-ended questions excluded. \\

TVBench
& 1,971 & 2,205
& Macro accuracy (9 tasks)
& Action Antonym excluded (320 questions); remaining nine tasks included. \\

PhysicalAI
& 1,027 & 1,214
& Micro accuracy (1,214)
& Full evaluation set. \\

TOMATO
& 1,397 & 1,484
& Micro accuracy (1,484)
& Full evaluation set. \\

MotionBench
& 2,706 & 4,018
& Micro accuracy (4,018)
& Development split only. \\

AoTBench
& 996 & 1,992
& V2T pair accuracy (996 pairs)
& Only the video-to-text paired subset contributes to Table 1. \\

Vinoground
& 1,000 & 1,000
& Text score (500 pairs)
& Text score reported; Video and Group tasks use concatenated clips that may be undersampled with eight frames. \\

\bottomrule
\end{tabular}
\end{table*}

%% file: sec/tables/supp_output_parsing.tex
\begin{table*}[t]
    \centering
    \small
    \begin{tabular}{lcl}
        \toprule
        \textbf{Benchmark} & \textbf{Max. New Tokens} & \textbf{Output Parsing} \\
        \midrule
        AoT-PsyPhyBench & 16 & Exclusive match of forward or backward \\
        VCR-Bench-MC   & 32 & Strict explicit-answer extraction \\
        TVBench        & 32 & Standard \texttt{lmms-eval} parser \\
        PhysicalAI     & 2048 & Standard multiple-choice regex parser \\
        TOMATO         & 1024 & Explicit-answer extraction with structured-answer support \\
        MotionBench    & 64 & Standard parser without character-based fallback \\
        AoTBench       & 1024 & Strict explicit-answer extraction \\
        Vinoground     & 16 & Strict explicit-answer extraction \\
        \bottomrule
    \end{tabular}
    \caption{\textbf{Generation limits and output parsing.}
    Benchmark-specific generation limits and parsing procedures
    used for the \IVChat{} and \VCChat{} evaluations.
    Unparseable responses are counted as incorrect.}
    \label{tab:parsers}
\end{table*}

%% file: sec/supp_content/training_supervision_baseline_comparisons.tex
\section{Training Supervision and Baseline Comparisons}

\subsection{Effect of training data composition on improving temporal reasoning for TEMPURA}

We investigate how different training-data mixtures affect temporal reasoning and broader video understanding. Rather than relying exclusively on temporal supervision, we combine spatial, temporal, and general video-reasoning tasks to improve temporal reasoning while maintaining broader video-understanding capabilities. Table~\ref{tab:mixture_composition} summarizes four mixtures, each containing $494{,}576$ training examples. SSv2-Centric combines Arrow-of-Time and action-recognition supervision with a VideoGPT+~\cite{maaz2024videogpt+} instruction-tuning stream containing SSv2 classification, CLEVRER~\cite{yi2020clevrer}, and NExT-QA~\cite{xiao2021nextqa} examples. Temporal-Focused instead emphasizes chirality, event ordering, motion reasoning, and temporal grounding, alongside Arrow-of-Time and general video question answering. Temporal-Focused (Rebalanced) increases the proportions of Arrow-of-Time and motion-reasoning examples by reducing temporal grounding. Finally, Temporal-Diverse includes all seven supervision categories, combining temporal reasoning with action recognition and general video understanding.

\input{sec/tables/expt_supp_data_training_composition}

\paragraph{Training-data sources.}
Our training mixtures draw from the training splits of Something-Something V2 (SSv2)~\cite{goyal2017something}, Charades~\cite{sigurdsson2016hollywood}, STAR~\cite{wu2021star}, NExT-QA~\cite{xiao2021nextqa}, and CLEVRER~\cite{yi2020clevrer}. For CLEVRER and NExT-QA, we use question-answer examples from the VideoGPT+~\cite{maaz2024videogpt+} instruction-tuning release, reformatted with shuffled answer options. We additionally construct temporal supervision from existing dataset annotations, including forward/reversed playback questions from SSv2, opposing-action and object-state questions from SSv2 labels, and event-ordering and temporal-grounding questions derived from Charades action intervals and STAR keyframes.

Each mixture follows fixed sampling quotas, with additional shuffled passes over a source pool when
its quota exceeds the number of available examples. Consequently, the $494{,}576$ training exposures in
Temporal-Diverse correspond to $317{,}734$ distinct questions from $148{,}028$ videos.

\paragraph{Results.}
Table~\ref{tab:data_composition} compares these mixtures using the $4.26$M-parameter \LQCA{} router, with the architecture and training budget held fixed. SSv2-Centric achieves the highest AoT-PsyPhyBench~\cite{psyphybench} accuracy ($89.70\%$), whereas Temporal-Focused achieves the highest average across all eight benchmarks ($38.59\%$). Temporal-Diverse achieves the highest Other-7 average (\green{32.03\%}), but its AoT-PsyPhyBench accuracy decreases to $76.13\%$. Rebalancing the Temporal-Focused mixture improves MotionBench accuracy from $39.00\%$ to $42.86\%$, but reduces Avg-8 from $38.59\%$ to $37.77\%$. We use Temporal-Diverse in our main experiments because it includes all seven supervision categories and achieves the highest Other-7 average, although this comes at the cost of lower AoT-PsyPhyBench accuracy for the $4.26$M-parameter \LQCA{} router.

\input{sec/tables/expt_supp_data_training_results}

We also compare SSv2-Centric and Temporal-Diverse using the smaller $1.09$M-parameter \LQCA{} and $11.28$M-parameter \FrameMLP{} routers. Temporal-Diverse improves their eight-benchmark averages from $35.67\%$ to \green{38.15\%} and from $36.79\%$ to \green{37.34\%}, respectively, while reducing AoT-PsyPhyBench~\cite{psyphybench} accuracy by $1.51$ and $1.76$ percentage points. Together, these results show that the composition of training supervision influences the trade-off between temporal-direction recognition and broader video understanding, with no single mixture performing best across all evaluated metrics and router configurations.

\subsection{Effect of Directional Augmentation Across Routing Architectures}
\label{sec:supp_directional_aug}

\paragraph{Experimental setup.}
To investigate whether the benefits of directional augmentation generalize across routing architectures, we apply the same augmentation strategy used for \AttnPool{} to \FrameMLP{} and \LQCA{}. All configurations use \IVChat{} \texttt{layer 11}, eight relay tokens, and approximately $1$M trainable parameters, with the pretrained backbone frozen. Each standard--augmented pair shares the same $494,576$ source training rows, data order, optimizer configuration, and $123,644$ training steps. We evaluate all six models at the final checkpoint to ensure a consistent comparison.

\paragraph{Directional augmentation.}
The augmentation introduces four components: (i) direction-sensitive caption questions that distinguish opposing actions (e.g., opening vs. closing), including temporally reversed clips; (ii) event-order questions constructed by concatenating clips of different actions; (iii) randomized multiple-choice answer ordering; and (iv) forward/reversed Arrow-of-Time pairs with an auxiliary consistency loss. In total, $27,455$ action-recognition examples are converted into caption or event-order questions, and $98,915$ Arrow-of-Time examples receive reversed counterparts. Although the source data and optimizer-step budget remain fixed, the additional sequences and consistency objective make this a supervision-augmented rather than compute-matched comparison.

\paragraph{Results.}
As shown in Table~\ref{tab:directional_aug}, directional augmentation improves AoT-PsyPhyBench~\cite{psyphybench} accuracy across all three routing architectures, with gains of \green{10.55}, \green{6.03}, and \green{4.00} percentage points for \FrameMLP{}, \LQCA{}, and \AttnPool{}, respectively. These improvements also extend to Avg-8, increasing by \green{2.76}, \green{1.29}, and \green{0.88} points. \FrameMLP{} improves across all eight benchmarks and achieves the highest augmented Avg-8 (\green{39.86\%}), while \LQCA{} attains the highest AoT-PsyPhyBench~\cite{psyphybench} accuracy (\green{91.71\%}). Overall, these results demonstrate that the benefits of directional augmentation extend beyond \AttnPool{} to different routing architectures, rather than being specific to a particular aggregation mechanism.

\input{sec/tables/supp_augmentation}

\subsection{Are the boosts just from data or routing?}
\paragraph{Motivation and Experimental Setup.}
To investigate whether the improvements arise solely from temporal supervision, we compare {\tempura} against decoder fine-tuning using Low-Rank Adaptation (LoRA)~\cite{hu2022lora}. LoRA provides a parameter-efficient alternative for adapting the same pretrained Video-MLLM using the same training supervision, without introducing intermediate-feature routing. Both approaches use \IVChat{}, the Temporal-Diverse training mixture employed in our main experiments (Sec.4.1), and the same eight-benchmark evaluation protocol, with comparable trainable parameter budgets. For the comparison with \LQCA{}, both approaches use the same sequence of $494{,}576$ training examples, training objective, number of optimizer steps, and final-checkpoint selection protocol. However, they adapt different components: LoRA introduces trainable adapters within the language decoder's attention layers, whereas {\tempura} keeps the pretrained backbone frozen and trains only the intermediate-feature router.

\paragraph{LoRA configuration.}
We apply LoRA to the query, key, value, and output projections of all $32$ attention layers in the \IVChat{} language decoder, keeping all pretrained model parameters frozen. We evaluate two ranks, $r=1$ and $r=5$, corresponding to $0.85$M and $4.26$M trainable parameters, respectively. These ranks are selected prior to evaluation to approximately match the parameter budgets of our $1.09$M and $4.26$M-parameter \LQCA{} routers. Both configurations use a scaling factor of $\alpha/r=2$ and a dropout rate of $0.05$. The LoRA matrices are initialized such that the initial adapter update is zero.

\paragraph{Training settings.}
Both configurations are trained using the Temporal-Diverse training mixture for $123{,}644$ optimizer steps with an effective batch size of four, AdamW, weight decay of $0.02$, gradient clipping of $1.0$, and random seed $42$. We use a learning rate of $2\times10^{-5}$, with linear warmup over the first $3{,}709$ steps followed by a constant learning rate. This learning rate was selected through preliminary experiments using the $r=5$ configuration on the SSv2-Centric training mixture and subsequently used for both ranks. Following the checkpoint-selection protocol for our routers, we evaluate the final training checkpoint.

\paragraph{Results.}
As shown in Tab~\ref{tab:lora_comparison}, at approximately $1$M trainable parameters, \FrameMLP{}, \LQCA{}, and \AttnPool{} outperform decoder-LoRA on AoT-PsyPhyBench~\cite{psyphybench} by \green{21.6}, \green{32.2}, and \green{30.7} percentage points, respectively. All three routers also achieve higher Avg-8 accuracy. At approximately $4$M parameters, \LQCA{} substantially outperforms decoder-LoRA on AoT-PsyPhyBench~\cite{psyphybench} (\green{76.13\%} versus $53.77\%$), while their Avg-8 scores are comparable ($37.55\%$ versus $37.45\%$). The complete per-benchmark results for both decoder-LoRA configurations are provided in Tab.~\ref{tab:lora_full_results}.

\input{sec/tables/expt_lora_results}

\input{sec/tables/expt_lora_results_full_supp}

\paragraph{Effect of LoRA rank.}
Increasing the rank from $1$ to $5$ improves Avg-8 from $35.64\%$ to $37.45\%$, while AoT-PsyPhyBench~\cite{psyphybench} accuracy changes only slightly ($53.52\%$ to $53.77\%$). Thus, increasing decoder-LoRA capacity improves overall benchmark performance in this comparison but yields limited additional gains in temporal-direction recognition.

\paragraph{Discussion.}
These results suggest that intermediate-feature routing is particularly effective for temporal-direction recognition under comparable supervision and parameter budgets. However, because LoRA adapts the language decoder while {\tempura} trains a lightweight router with the decoder frozen, this comparison does not isolate the effect of routing alone.

\subsection{Rationale for the CLIP-Based Control}

We use CLIP ViT-L/14~\cite{radford2021clip} as a control to investigate whether the improvements from {\tempura} arise simply from providing additional visual tokens to the language decoder or from the intermediate visual representations used to construct them. CLIP provides image-text-aligned visual representations containing semantic and appearance information. However, unlike the video-centric encoder of \IVChat{}, CLIP encodes each frame independently, without explicitly modeling cross-frame interactions.

To maintain a comparable experimental setup, we replace the intermediate visual features used by \FrameMLP{} with final-layer patch features extracted from a frozen CLIP encoder. In both configurations, the native \IVChat{} visual pathway remains unchanged. Both configurations spatially average the patch features within each frame and apply a shared MLP to produce eight additional visual tokens. We use the same training mixture and comparable trainable parameter budgets (approximately $4.2$M), while keeping the pretrained Video-MLLM components frozen.

As discussed in Sec.4.3, \FrameMLP{} outperforms the CLIP-based control by \green{29.2} percentage points on AoT-PsyPhyBench~\cite{psyphybench} and \green{3.4} points on Avg-8. These results suggest that the improvements from {\tempura} depend not only on providing additional visual tokens but also on the representations used to construct them. However, since the two configurations differ in encoder architecture, pretraining, and feature extraction depth, this comparison does not isolate the effect of cross-frame encoding alone.

%% file: sec/tables/expt_supp_data_training_composition.tex
\begin{table*}[t]
    \centering
    \caption{
    \textbf{Training-mixture composition.}
    Proportion of training examples (\%) assigned to each
    supervision category across four mixtures.
    All mixtures contain 494,576 training examples.
    Source datasets correspond to the three temporal mixtures.
    }
    \label{tab:mixture_composition}

    \scriptsize
    \setlength{\tabcolsep}{4pt}
    \begin{tabular*}{\textwidth}{
        @{\extracolsep{\fill}}llcccc@{}
    }
        \toprule
        \textbf{Category} &
        \textbf{Source datasets} &
        \shortstack{\textbf{SSv2-}\\\textbf{Centric}} &
        \shortstack{\textbf{Temporal-}\\\textbf{Focused}} &
        \shortstack{\textbf{Temporal-Focused}\\\textbf{(Rebalanced)}} &
        \shortstack{\textbf{Temporal-Diverse}\\\textbf{(Ours)}} \\
        \midrule

        Arrow-of-Time
            & SSv2
            & 34.16 & 20.00 & 26.00 & 20.00 \\

        Action recognition
            & SSv2
            & 34.15 & 0.00 & 0.00 & 10.00 \\

        Chirality / object state
            & SSv2
            & -- & 15.00 & 15.00 & 15.00 \\

        Event ordering
            & \shortstack[l]{Charades, STAR,\\NExT-QA}
            & -- & 15.00 & 15.00 & 15.00 \\

        Motion reasoning
            & SSv2, CLEVRER
            & -- & 15.00 & 19.00 & 15.00 \\

        Temporal grounding / counting
            & \shortstack[l]{Charades, STAR,\\CLEVRER}
            & -- & 25.00 & 15.00 & 20.00 \\

        Video QA / general reasoning
            & NExT-QA
            & 31.69 & 10.00 & 10.00 & 5.00 \\

        \bottomrule
    \end{tabular*}

    \vspace{3pt}
    \begin{minipage}{\textwidth}
        \footnotesize
        \emph{Note:} The source-dataset column describes
        the three temporal mixtures. For SSv2-Centric,
        the Video QA category denotes the original
        VideoGPT+ sampling stream, comprising SSv2
        classification, CLEVRER reasoning, and NExT-QA
        examples.
    \end{minipage}
\end{table*}

%% file: sec/tables/expt_supp_data_training_results.tex
\begin{table*}[t]
    \centering
    \caption{
    \textbf{Effect of training supervision on TEMPURA.}
    We evaluate four training mixtures for LQCA (4.26M parameters) and compare SSv2-Centric and Temporal-Diverse supervision across additional routing configurations. All scores are accuracy (\%). Other-7 is the unweighted mean across the seven benchmarks excluding AoT-PsyPhyBench~\cite{psyphybench}, while Avg-8 is the unweighted mean across all eight benchmarks. All methods use \IVChat{}, \texttt{layer 11}, and eight relay tokens, with the pretrained backbone frozen.
    }
    \label{tab:data_composition}
    \resizebox{\textwidth}{!}{%
    \begin{tabular}{lrllrrrrrrrrrr}
        \toprule
        \textbf{Router} &
        \textbf{Params. (M)} &
        \textbf{Training Mixture} &
        \textbf{Aug.} &
        \textbf{AoT-PPB} &
        \textbf{VCR-MC} &
        \textbf{TVB} &
        \textbf{PhysAI} &
        \textbf{TOMATO} &
        \textbf{Motion} &
        \textbf{AoTBench} &
        \textbf{Vino} &
        \textbf{Other-7} &
        \textbf{Avg-8} \\
        \midrule

        LQCA & 4.26 & SSv2-Centric & No &
        \textbf{89.70} & 33.53 & 35.28 & 41.02 & 27.16 &
        40.09 & 10.94 & 27.00 & 30.72 & 38.09 \\

        LQCA & 4.26 & Temporal-Diverse & No &
        76.13 & 33.92 & \textbf{37.00} & \textbf{43.57} & 25.61 &
        40.17 & 15.16 & 28.80 & \textbf{32.03} & 37.55 \\

        LQCA & 4.26 & Temporal-Focused & No &
        85.93 & \textbf{35.69} & 33.44 & 34.84 & \textbf{27.96} &
        39.00 & \textbf{17.27} & \textbf{34.60} & 31.83 & \textbf{38.59} \\

        LQCA & 4.26 & Temporal-Focused (Rebalanced) & No &
        86.43 & 33.53 & 35.55 & 40.94 & 27.16 &
        \textbf{42.86} & 7.53 & 28.20 & 30.82 & 37.77 \\

        \midrule

        LQCA & 1.09 & SSv2-Centric & No &
        87.19 & 32.16 & 34.33 & 32.04 & 27.02 &
        34.69 & 9.54 & 28.40 & 28.31 & 35.67 \\

        LQCA & 1.09 & Temporal-Diverse & No &
        85.68 & 34.51 & 37.08 & 39.21 & 26.68 &
        38.97 & 15.46 & 27.60 & 31.36 & 38.15 \\

        \midrule

        Frame-MLP & 11.28 & SSv2-Centric & No &
        \textbf{83.17} & 32.55 & 33.24 & \textbf{42.50} & \textbf{27.36} &
        37.23 & 9.64 & \textbf{28.60} & 30.16 & 36.79 \\

        Frame-MLP & 11.28 & Temporal-Diverse & No &
        81.41 & \textbf{36.86} & \textbf{34.82} & 40.36 & 25.13 &
        \textbf{38.25} & \textbf{14.06} & 27.80 & \textbf{31.04} & \textbf{37.34} \\

        \bottomrule
    \end{tabular}%
    }
\end{table*}

%% file: sec/tables/supp_augmentation.tex
\begin{table*}[t]
    \centering
    \caption{
    \textbf{Effect of directional augmentation across routing architectures.}
    All configurations use \IVChat{} \texttt{layer 11}, eight relay tokens, and a frozen backbone. All scores are accuracy (\%). Avg-8 is the unweighted mean across all eight benchmarks. Best results within each routing architecture are shown in bold.
    }
    \label{tab:directional_aug}
    \resizebox{\textwidth}{!}{%
    \begin{tabular}{lrlrrrrrrrrr}
        \toprule
        \textbf{Router} & \textbf{Params. (M)} & \textbf{Aug.} &
        \textbf{AoT-PPB} & \textbf{VCR-MC} &
        \textbf{TVB} & \textbf{PhysAI} &
        \textbf{TOMATO} & \textbf{Motion} &
        \textbf{AoTBench} & \textbf{Vino} &
        \textbf{Avg-8} \\
        \midrule
        Frame-MLP & 1.06 & No &
        75.13 & 33.73 & 36.73 & 43.16 & 24.19 &
        40.29 & 14.96 & 28.60 & 37.10 \\
        Frame-MLP & 1.06 & Yes &
        \textbf{85.68} & \textbf{35.10} & \textbf{38.20} &
        \textbf{43.74} & \textbf{27.22} &
        \textbf{41.21} & \textbf{15.16} &
        \textbf{32.60} & \textbf{39.86} \\
        \midrule
        LQCA & 1.09 & No &
        85.68 & \textbf{34.51} & \textbf{37.08} &
        39.21 & \textbf{26.68} &
        \textbf{38.97} & 15.46 & 27.60 & 38.15 \\
        LQCA & 1.09 & Yes &
        \textbf{91.71} & 34.31 & 35.66 &
        \textbf{43.16} & 26.48 &
        38.30 & \textbf{15.86} &
        \textbf{30.00} & \textbf{39.44} \\
        \midrule
        AttnPool & 1.08 & No &
        84.20 & \textbf{35.29} & 36.90 &
        \textbf{42.26} & \textbf{27.76} &
        36.64 & \textbf{13.96} & 30.00 & 38.38 \\
        AttnPool & 1.08 & Yes &
        \textbf{88.20} & 33.73 & \textbf{38.03} &
        42.01 & 27.36 &
        \textbf{38.97} & 13.76 &
        \textbf{32.00} & \textbf{39.26} \\
        \bottomrule
    \end{tabular}%
    }
\end{table*}

%% file: sec/tables/expt_lora_results.tex
\begin{table}[t]
\centering
\small
\setlength{\tabcolsep}{4pt}
\caption{Intermediate-feature routing vs.\ decoder
fine-tuning. We compare TEMPURA routers against
decoder-LoRA under the same Temporal-Diverse
training mixture and training budget.
Avg-8 denotes the unweighted mean accuracy
across all eight benchmarks.
All scores are accuracy (\%).}
\label{tab:lora_comparison}
\begin{tabular}{lrrr}
\toprule
Method & Params. (M) & AoT-PPB & Avg-8 \\
\midrule
\multicolumn{4}{l}{\textit{Approximately 1M parameters}} \\
Decoder-LoRA ($r=1$) & 0.85 & 53.52 & 35.64 \\
Frame-MLP & 1.06 & 75.13 & 37.10 \\
LQCA & 1.09 & \textbf{85.68} & 38.15 \\
AttnPool & 1.08 & 84.20 & \textbf{38.38} \\
\midrule
\multicolumn{4}{l}{\textit{Approximately 4M parameters}} \\
Decoder-LoRA ($r=5$) & 4.26 & 53.77 & 37.45 \\
Frame-MLP & 4.23 & \textbf{78.14} & 36.73 \\
LQCA & 4.26 & 76.13 & \textbf{37.55} \\
\bottomrule
\end{tabular}
\end{table}

%% file: sec/tables/expt_lora_results_full_supp.tex
\begin{table*}[t]
\centering
\small
\setlength{\tabcolsep}{5pt}
\caption{Complete decoder-LoRA results on the eight
evaluation benchmarks. Both configurations use
\IVChat{} and the Temporal-Diverse
training mixture. All results are accuracy (\%).
Avg-8 denotes the unweighted mean accuracy
across all eight benchmarks.}
\label{tab:lora_full_results}
\begin{tabular}{lrrrrrrrrr}
\toprule
Method & AoT-PPB & VCR-MC & TVB & PhysAI &
TOMATO & Motion & AoTBench & Vino & Avg-8 \\
\midrule
LoRA ($r=1$) & 53.52 & 35.88 & 39.29 & 43.41 &
29.31 & 32.63 & 18.67 & 32.40 & 35.64 \\
LoRA ($r=5$) & 53.77 & 35.69 & 41.25 & 38.06 &
29.99 & 42.93 & 22.29 & 35.60 & 37.45 \\
\bottomrule
\end{tabular}
\end{table*}

%% file: sec/supp_content/additional_exp_ablations.tex
\section{Probing and Routing Design Ablations}

\subsection{Effect of Probe Architecture.}
\input{sec/figure-latex/fig_supp_attn_probing}
We investigate whether the temporal-direction advantage of intermediate visual features depends on the probe architecture. Using frozen \IVChat{} features from \texttt{layer 11} (L11) and \texttt{layer 38} (L38), we evaluate eight configurations that vary feature aggregation (mean pooling or learned-query cross-attention), prediction head (linear or MLP), and the use of LayerNorm.

All probes are trained for one epoch on 168,913 SSv2-AoT training examples, with each source video assigned either its forward or reversed playback direction. We use eight sampled frames, AdamW with learning rate $10^{-4}$ and weight decay $10^{-4}$, and a single seed. We evaluate the final probe checkpoints on the SSv2-AoT validation split (24,777 clips) and, without further training or model selection, on AoT-PsyPhyBench~\cite{psyphybench}.

\paragraph{Probe architectures.}
Each probe operates on 2,048 patch tokens (8 frames $\times$ 256 patches, $D=1408$) extracted from the specified encoder layer, excluding the CLS token. Mean pooling averages features across all spatial and temporal positions. Learned-query attention pooling instead uses a single learned query with 16-head cross-attention over the same tokens, with learned query, key, value, and output projections. No additional positional encoding is introduced by the probe. When enabled, LayerNorm is applied after aggregation and before the prediction head. The linear head maps $1408\rightarrow 2$, while the MLP head uses $1408\rightarrow 512\rightarrow 2$ with GELU activation and no dropout.

\paragraph{Results.} As shown in Table~\ref{tab:supp_probe_ablation}, \texttt{layer 11} consistently outperforms \texttt{layer 38} across all eight probe configurations on both datasets. On AoT-PsyPhyBench~\cite{psyphybench}, the intermediate-layer advantage ranges from \green{11.8} to \green{34.2} percentage points.
Fig.~\ref{fig:supp_probe_comparison} further illustrates this trend for the mean-pooled linear and attentive probes on \IVChat{}.
\input{sec/tables/supp_probing_ablation}

Absolute accuracy also varies substantially across probing architectures. Mean-pooled probes achieve only 52.5--54.8\% on AoT-PsyPhyBench~\cite{psyphybench} using \texttt{layer 38} features, whereas attention-based probes achieve 64.3--86.2\%. On SSv2-AoT validation, attention-based probes also achieve 94.5--96.9\% using \texttt{layer 38} features.

These results show that the intermediate-layer advantage persists across different aggregation, prediction-head, and normalization choices. However, the evaluated architectures use substantially different probe parameter counts. The comparison therefore establishes the robustness of the \texttt{layer 11}--\texttt{layer 38} difference within each architecture, rather than isolating the effect of probe capacity.

\subsection{Why Append Rather Than Add Intermediate Features?}
\label{sec:append_vs_add}

{\tempura} routes temporally informative intermediate-layer features to the language decoder by appending learned relay tokens to the native visual representations. An alternative is to integrate these features directly into the final visual-encoder representations through element-wise addition, analogous to a residual connection. We investigate whether this alternative can recover temporal information without introducing additional visual tokens.

\paragraph{Training-free residual addition.}
We first evaluate direct feature addition without trainable parameters. We use \texttt{layer 11} (L11) of \IVChat{} as the source of intermediate representations, following the layer-wise probing results in Sec.3.1. L11 achieves the highest SSv2-AoT validation accuracy (81.5\%), compared with 56.5\% at the final encoder layer (L38), and is also the source layer used by TEMPURA.

Let $H_{11}$ and $H_j$ denote the patch-token representations at the source and target encoder layers,
respectively. We perform element-wise addition:

\begin{equation}
    H_j' = H_j + \alpha H_{11},
\end{equation}

where $\alpha$ is a fixed scaling coefficient controlling the contribution of intermediate features. Our primary training-free baseline injects \texttt{layer 11} features into \texttt{layer 38} with $\alpha=1$, corresponding to direct, unscaled
residual addition. The modified features are passed through the original frozen LayerNorm and Q-Former, while the CLS token remains unchanged.

\textbf{Cross-attention addition.}
Direct addition does not account for differences between intermediate and final-layer feature representations. We therefore investigate whether a lightweight, learned cross-attention adapter can more effectively integrate intermediate temporal information into the existing visual pathway.

To provide a parameter-matched comparison with {\tempura} \LQCA{}, we use eight learned queries to attend over all $2,048$ \texttt{layer 11} patch tokens, with $64$-dimensional query/key projections and the original $1,408$-dimensional patch features as values. A shared MLP transforms the eight aggregated representations into correction vectors $A\in\mathbb{R}^{8\times1408}$.

A learned mixing matrix
$W_{\mathrm{mix}}\in\mathbb{R}^{2048\times8}$
distributes the eight correction vectors across the
$2,048$ final-layer patch positions, producing a
correction for each patch:

\begin{equation}
    H_{38}' = H_{38} + W_{\mathrm{mix}}A.
\end{equation}

The mixing matrix is initialized with frame-specific assignments, and the final MLP layer is zero-initialized so that the model initially reproduces the native visual pathway. The learned corrections are added to the \texttt{layer 38} patch-token representations before the final frozen LayerNorm and Q-Former, while the CLS token remains unchanged.

Cross-attention addition contains $1,093,818$ trainable parameters, closely matching {\tempura} \LQCA{}'s
$1,093,760$ parameters. Both methods use eight learned queries to aggregate intermediate information across
the video. However, \LQCA{} projects the resulting representations into eight additional language-side
relay tokens, whereas cross-attention addition integrates them into the existing final-layer patch representations.

\paragraph{Training protocol.}
The learned cross-attention addition adapter uses the same Temporal-Diverse supervision sequence, 123,644 optimization steps, effective batch size of four, and final-checkpoint selection protocol as its {\tempura} \LQCA{} counterpart. All pretrained visual-encoder, connector, and language-decoder parameters remain frozen.

\paragraph{Results.}
As shown in Table~\ref{tab:append_vs_add}, direct residual addition provides negligible improvement over the native model ($30.44\%$ vs.\ $30.23\%$ Avg-8). Learned cross-attention addition performs substantially better, improving Avg-8 to $35.69\%$ and AoT-PsyPhyBench~\cite{psyphybench} accuracy to $65.83\%$. However, the parameter-matched {\tempura} \LQCA{} achieves higher performance, outperforming cross-attention addition by \green{19.85} percentage points on AoT-PsyPhyBench~\cite{psyphybench} and \green{2.46} points on Avg-8. These results suggest that appending learned relay tokens provides a more effective mechanism for leveraging intermediate temporal representations than integrating them into the existing visual pathway under the evaluated configurations.

\input{sec/tables/supp_layer_adding}

\subsection{Do Relay Tokens Complement or Replace Native Visual Tokens?}
\label{sec:relay_only_ablation}

We compare three configurations of compact \LQCA{} ($1.09$M trainable parameters) on frozen \IVChat{}. \textit{Native + Relay} uses $96$ native visual tokens and $8$ relay tokens. \textit{Relay-Only} (Inference) uses the same checkpoint but removes the native tokens only at inference. \textit{Relay-Only (Trained)} is an independently trained relay-only router that uses 8 relay tokens during both training and inference, following the same training recipe as \textit{Native + Relay}.

\input{sec/tables/supp_relay_tokens}

As shown in Tab.~\ref{tab:lqca_relay_only}, removing native tokens at inference reduces Avg-8 substantially from $38.15\%$ to $33.71\%$ a drop of \red{4.44} percentage points. Training the relay-only router does not recover the standard configuration's performance: \emph{Relay-Only (Trained)} achieves $31.82\%$ Avg-8, falling below \emph{Native + Relay} by \red{6.33} percentage points. These results support using relay tokens as complementary evidence alongside native visual tokens in this configuration.

\subsection{Additional Relay Tokens on Qwen2.5-VL}
\label{sec:qwen_relay_tokens}

We additionally evaluate an eight-token \FrameMLP{} variant on frozen \Qwen{}, using intermediate features from
layer $15$ and Temporal-Diverse training. Both router configurations have $3.74$M trainable parameters.
The eight-token variant pools two spatial regions per temporal bin, changing spatial pooling as well as the
number of relay tokens. This comparison therefore does not isolate the effect of token count alone.

\input{sec/tables/supp_qwen_relay_tokens_num}

As shown in~\cref{tab:qwen_relay_tokens}, both router configurations improve Avg-8 and AoT-PsyPhyBench~\cite{psyphybench} over the native
backbone. The eight-token variant achieves $38.98\%$ Avg-8, compared with \green{39.87\%} for the four-token
configuration. We therefore retain the four-token configuration in the main results table.

\subsection{Additional Closed-Source Model Results}
\label{sec:closed_source_results}
We report additional API-based evaluations in
Table~\ref{tab:astra_additional_results}.
Input protocols and failure-handling policies are detailed below.
\input{sec/tables/expt_astra_closed_source}

%% file: sec/figure-latex/fig_supp_attn_probing.tex
\begin{figure}[t]
    \centering
    \includegraphics[width=0.8\linewidth]{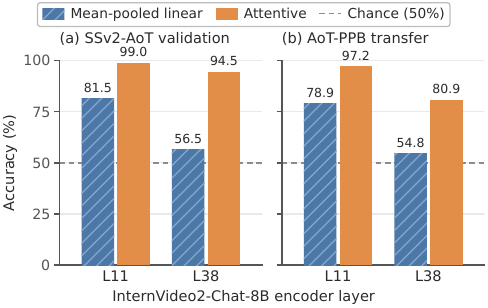}

    \caption{
        \textbf{Decoding temporal direction with mean-pooled and attentive probes.}
        Arrow-of-Time (AoT)~\cite{han2026tracing} accuracy on Something-Something-V2 (SSv2)~\cite{goyal2017something} validation videos and AoT-PsyPhyBench (AoT-PPB)~\cite{psyphybench} transfer, using frozen \IVChat{} features from \texttt{layer 11} (L11) and \texttt{layer 38} (L38). \emph{Mean-pooled linear} uses mean pooling, a linear head, and no LayerNorm (2.8K parameters).
        \emph{Attentive} uses learned-query attention pooling, LayerNorm, and an MLP head (8.7M parameters). Both configurations correspond to single-seed results in Tab.~\ref{tab:supp_probe_ablation}. \texttt{layer 11} outperforms \texttt{layer 38} on both datasets for both probe architectures.
    }

    \label{fig:supp_probe_comparison}
\end{figure}

%% file: sec/tables/supp_probing_ablation.tex
\begin{table}[t]
\centering
\caption{\textbf{Effect of probe architecture.}
Temporal-direction accuracy (\%; higher is better) on the
Something-Something-V2 (SSv2) Arrow-of-Time (AoT) validation
split and AoT-PsyPhyBench (AoT-PPB)~\cite{psyphybench}.
Probes are trained on SSv2-AoT described in
Fig.2 and evaluated on
AoT-PPB without additional training. We compare intermediate
(\texttt{layer 11}) and final (\texttt{layer 38}) \IVChat{}
features. \textbf{Agg.} denotes feature aggregation,
\textbf{LN} denotes LayerNorm, and \textbf{Params} counts
trainable probe parameters. For each probe configuration
and dataset, the higher accuracy is shown in bold.}
\label{tab:supp_probe_ablation}
\small
\setlength{\tabcolsep}{6pt}
\begin{tabular}{@{}lccrrrrr@{}}
\toprule
 & & & & \multicolumn{2}{c}{\textbf{SSv2-AoT Val.}}
 & \multicolumn{2}{c}{\textbf{AoT-PPB}} \\
\cmidrule(lr){5-6}
\cmidrule(l){7-8}
\textbf{Agg.} & \textbf{Head} & \textbf{LN} & \textbf{Params}
& \textbf{L11} & \textbf{L38}
& \textbf{L11} & \textbf{L38} \\
\midrule
Mean & Linear & No & 2.8K
& \textbf{81.5} & 56.5 & \textbf{78.9} & 54.8 \\
Mean & MLP & No & 722K
& \textbf{80.4} & 56.7 & \textbf{77.6} & 52.5 \\
Attn. & Linear & No & 7.9M
& \textbf{99.1} & 96.9 & \textbf{98.5} & 64.3 \\
Attn. & MLP & No & 8.7M
& \textbf{98.9} & 96.4 & \textbf{96.0} & 78.4 \\
\midrule
Mean & Linear & Yes & 5.6K
& \textbf{84.6} & 56.7 & \textbf{82.4} & 53.3 \\
Mean & MLP & Yes & 725K
& \textbf{85.2} & 57.7 & \textbf{82.9} & 53.0 \\
Attn. & Linear & Yes & 7.9M
& \textbf{99.3} & 96.6 & \textbf{98.0} & 86.2 \\
Attn. & MLP & Yes & 8.7M
& \textbf{99.0} & 94.5 & \textbf{97.2} & 80.9 \\
\bottomrule
\end{tabular}
\end{table}

%% file: sec/tables/supp_layer_adding.tex
\begin{table*}[t]
\centering
\small
\setlength{\tabcolsep}{8pt}
\begin{tabular}{lccc}
\toprule
Method & Params. (M) & AoT-PPB & Avg-8 \\
\midrule
Native (frozen) & 0 & 48.49 & 30.23 \\
\midrule
\multicolumn{4}{l}{\textit{Training-free addition}} \\
L11 $\rightarrow$ L38, $\alpha=1$ & 0 & 47.99 & 30.44 \\
\midrule
\multicolumn{4}{l}{\textit{Learned cross-attention addition}} \\
Cross-attention addition & 1.09 & 65.83 & 35.69 \\
\midrule
\multicolumn{4}{l}{\textit{TEMPURA: appended relay tokens}} \\
\LQCA{} & 1.09 & \textbf{85.68} & \textbf{38.15} \\
\bottomrule
\end{tabular}
\caption{\textbf{Element-wise addition versus relay-token appending.}
All methods use frozen \IVChat{} and intermediate features from layer 11 (L11). AoT-PsyPhyBench~\cite{psyphybench} and Avg-8 are obtained from full Video-MLLM generation evaluations. The learned cross-attention method retains 96 native visual tokens, whereas {\tempura} \LQCA{} appends eight relay tokens. Results are accuracies (\%); Avg-8 is the unweighted average across eight benchmarks.
}
\label{tab:append_vs_add}
\end{table*}

%% file: sec/tables/supp_relay_tokens.tex
\begin{table}[t]
\centering
\small
\caption{Native-token ablation with compact \LQCA{}. Scores are percentages from one training seed.
\emph{Native + Relay} uses both native and relay tokens during training and inference. \emph{Relay-Only (Inference)} removes native tokens only at inference using the same trained checkpoint. \emph{Relay-Only (Trained)} is independently trained and evaluated with relay tokens only. Avg-8 averages all eight benchmarks.}
\label{tab:lqca_relay_only}
\setlength{\tabcolsep}{4pt}
\begin{tabular}{lrrr}
\toprule
Benchmark &
\shortstack{Native\\+ Relay} &
\shortstack{Relay-Only\\(Inference)} &
\shortstack{Relay-Only\\(Trained)} \\
\midrule
AoT-PPB      & 85.68 & \textbf{87.19} & 74.62 \\
VCR-Bench-MC & \textbf{34.51} & 28.24 & 29.22 \\
TVBench      & \textbf{37.08} & 32.75 & 31.15 \\
PhysicalAI   & \textbf{39.21} & 35.34 & 35.83 \\
TOMATO       & \textbf{26.68} & 23.99 & 25.34 \\
MotionBench  & \textbf{38.97} & 28.32 & 28.94 \\
AoTBench     & \textbf{15.46} &  8.84 &  6.83 \\
Vinoground   & \textbf{27.60} & 25.00 & 22.60 \\
\midrule
Avg-8        & \textbf{38.15} & 33.71 & 31.82 \\
\bottomrule
\end{tabular}
\end{table}

%% file: sec/tables/supp_qwen_relay_tokens_num.tex
\begin{table}[t]
\centering
\small
\caption{\FrameMLP{} configurations on frozen \Qwen{}.
Scores are percentages. The two router configurations differ in spatial pooling
as well as relay-token count.}
\label{tab:qwen_relay_tokens}
\begin{tabular}{lrr}
\toprule
Configuration & AoT-PPB & Avg-8 \\
\midrule
Native              & 47.74 & 36.82 \\
Frame-MLP, 4 tokens  & \textbf{57.29} & \textbf{39.87} \\
Frame-MLP, 8 tokens  & 56.28 & 38.98 \\
\bottomrule
\end{tabular}
\end{table}

%% file: sec/tables/expt_astra_closed_source.tex
\begin{table}[t]
\centering
\small
\caption{Additional closed-source results (\%).
Inputs and evaluation coverage differ across models;
these are not matched-protocol model comparisons.
No cross-benchmark aggregate is reported.}
\label{tab:astra_additional_results}
\begin{tabular}{llrr}
\toprule
Benchmark & Metric & Astra & Gemini \\
\midrule
TimeBlind & Acc   & 83.75 & 80.79 \\
          & Q-Acc & 74.17 & 67.33 \\
          & V-Acc & 78.75 & 71.83 \\
          & I-Acc & 68.50 & 57.17 \\
\midrule
VinoGround & Text  & 90.80 & 82.29 \\
           & Video & 95.20 & 75.05 \\
           & Group & 88.00 & 67.61 \\
\midrule
TOMATO   & Acc      & -- & 71.36 \\
AoTBench & V2T pair & -- & 76.61 \\
\bottomrule
\end{tabular}
\end{table}

\paragraph{Models and inputs.}
The recorded API model identifiers are \texttt{gpt-6-astra}
and \texttt{gemini-3.6-flash}, using low reasoning effort
and high thinking level, respectively.
Astra receives extracted image frames, whereas Gemini
receives native video or extracted frames depending on
the benchmark. These evaluations use model-specific input
protocols and are reported separately from our matched
backbone comparisons.

\paragraph{TimeBlind.}
We report binary VQA accuracy (Acc), question accuracy (Q-Acc), video accuracy (V-Acc), and instance accuracy (I-Acc), the benchmark's primary metric. On TimeBlind~\cite{timeblind}, Astra uses frames sampled
at $1$ FPS, capped at $64$ frames per video. Gemini receives native video with a configured frame rate
of $1$ FPS. We apply the supplied TimeBlind scorer using the same denominator policy for both models: all $600$ four-question instances ($2{,}400$ question slots) are retained. Missing responses and responses in incomplete instances are invalidated; unparseable responses count as incorrect. Gemini's instance accuracy is therefore $343/600=57.17\%$. This differs from the $57.94\%$ obtained when evaluating only its $592$ complete instances.

\paragraph{VinoGround.}
On VinoGround~\cite{zhang2024vinoground}, Astra uses $32$ uniformly sampled frames per video, while Gemini
uses native video at $1$ FPS with the released prompt JSONs and their prescribed video inputs. Both evaluations use four forced-choice responses per pair. Text and Video scores require both corresponding responses to be correct; Group requires all four. The reported denominators are $500$ complete pairs for
Astra and $497$ for Gemini; the remaining three Gemini pairs each contain an API failure and are excluded here.
These prompt-based results are separate from the original likelihood-scoring protocol.

\paragraph{TOMATO.}
On TOMATO~\cite{shangguan2025tomato}, Gemini uses $16$ uniformly sampled frames per question and answers
$1{,}059$ of $1{,}484$ questions correctly ($71.36\%$).

\paragraph{AoTBench.}
On AoTBench~\cite{xue2026seeing}, Gemini uses $16$ uniformly sampled frames with a short-side resolution
of $224$ pixels. Following the video-to-text paired metric used in our main evaluation, both questions are answered correctly for $763$ of $996$ pairs ($76.61\%$). All pairs are retained, and four unparseable responses
count as incorrect. The individual-question accuracy of $86.90\%$ is a different metric and is not used as the paired score. Unlike our eight-frame open-model evaluations, the Gemini TOMATO and AoTBench runs use $16$ frames.

%% file: sec/supp_content/mechanist_analysis.tex
\section{Mechanistic Analysis of TEMPURA}

\subsection{Which Decoder Attention Heads Are Important for Relay Evidence?}

As in Sec.4.3, we swap relay tokens between forward and reversed videos using the compact \LQCA{} router ($1.09$M trainable parameters). However, instead of measuring prediction accuracy, we measure changes in the decoder's forward-versus-backward answer preference using the difference between their log probabilities. Inspired by~\cite{kim2026map,gandikota2026gaze}, we investigate which attention heads in the frozen decoder contribute to temporal-direction predictions by blocking their attention to the eight relay tokens while keeping model parameters unchanged. Using $60$ videos from AoT-PsyPhyBench~\cite{psyphybench}, we identify influential decoder attention heads by measuring how blocking their access to relay tokens changes the model's forward-versus-backward answer preference. We then select the smallest tested set of heads that reduced the influence of relay tokens on the decoder's answer preference by at least $50\%$, resulting in $32$ heads. On $139$ held-out AoT-PsyPhyBench~\cite{psyphybench} videos, blocking the selected $32$ heads reduced the effect of swapping relay tokens on the decoder's forward-versus-backward answer preference by \red{61.2\%}. To determine whether randomly selected decoder attention heads produce similar effects, we sample $20$ random sets of $32$ decoder attention heads. Each set preserves the number of heads selected from each decoder layer while randomly sampling different heads within those layers. Blocking these randomly selected heads reduces the influence of relay tokens on the decoder's answer preference by at most 5.9\%. To determine whether this reduction depends on attention to relay tokens, we instead block the same $32$ selected heads from attending to eight randomly selected native visual tokens while allowing them to continue attending to the relay tokens. This produces almost no change in the decoder's response to swapping relay tokens between forward and reversed videos. These experiments highlight how {\tempura}'s additional visual information influences the frozen decoder through a relatively small subset of its existing attention heads without requiring decoder fine-tuning.

\subsection{Which Visual Features Does \LQCA{} Use to Construct Relay Tokens?}

We investigate which intermediate visual features \LQCA{} relies on when constructing relay tokens and whether these features influence temporal-direction predictions. To measure the importance of individual visual tokens, we average the cross-attention weights across \LQCA{}'s eight learned queries and rank the $2,048$ intermediate visual tokens from all eight frames according to their average attention weights. We split the $199$ AoT-PsyPhyBench~\cite{psyphybench} videos into $60$ for token-budget selection and $139$ for evaluation.

To determine the token budget, we use a predefined heuristic requiring the selected tokens to account for at least $50\%$ of \LQCA{}'s attention weight on average across clips, while limiting the number of tokens replaced. Using the AoT-PsyPhyBench~\cite{psyphybench} $60$-video selection set, we evaluate six predefined token fractions ($1\%, 2\%, 5\%, 10\%, 20\%, 50\%$). We find that $5\%$ is the smallest tested fraction meeting this criterion, corresponding to $102$ of the $2,048$ visual tokens and  capturing \green{50.14\%} of the attention weight on average.

Using this $5\%$ token budget, we evaluate on the $139$ held-out AoT-PsyPhyBench~\cite{psyphybench} videos. For each clip, we identify the $102$ intermediate visual tokens receiving the highest attention from \LQCA{}. We replace these tokens with the corresponding intermediate features extracted from the same image patches in the reversed video, accounting for the reversed frame order. We then pass the modified visual features through the same trained \LQCA{} router to generate eight new relay tokens. The router parameters, native visual tokens, and language decoder remain unchanged.

Replacing the highest-attention tokens decreases clip accuracy from $85.61\%$ to $34.17\%$, a drop of \red{51.44} percentage points. In comparison, replacing randomly selected tokens matched by frame and feature norm gives $83.81\%$ accuracy (one random draw), while replacing the lowest-attention tokens gives $85.97\%$. These results suggest that the intermediate visual tokens receiving the most attention from \LQCA{} have a substantially greater influence on temporal-direction predictions under this intervention.

%% file: sec/supp_content/qualitative_examples.tex
\section{Qualitative Analysis}
\label{sec:qualitative_analysis}

We qualitatively examine the effect of {\tempura} on temporal reasoning by comparing its predictions with those of the native \IVChat{} model. We present selected examples in which {\tempura} corrects errors made by the native model. Unless otherwise stated, we use the compact \LQCA{} router with $1.09$M trainable parameters.
For each example, we visualize the sampled video frames, evaluation prompt, ground-truth answer, and predictions from both models.

\subsection{Arrow-of-Time Reasoning}
\label{sec:qualitative_aot}

We present qualitative examples from AoT-PsyPhyBench~\cite{psyphybench} in which {\tempura} correctly distinguishes forward and
backward playback, while the native model predicts forward playback for both directions. This behavior is
consistent with the strong forward-answer bias of the native model. {\tempura} improves clip-level
accuracy from $48.49\%$ to \green{85.68\%}. Figures~\ref{fig:qual_ppb_00269}--\ref{fig:qual_ppb_00115}
illustrate this improvement across different physical
processes and human actions.

\input{sec/figure-latex/fig_supp_aot_qualitative}

\subsection{Additional Temporal Reasoning Tasks}

Beyond explicit playback-direction classification, we visualize examples involving object motion direction,
camera motion, and temporal event ordering. Fig.~\ref{fig:qual_tvbench} illustrates fine-grained object motion understanding, while Fig.~\ref{fig:qual_motionbench} demonstrates reasoning about sequential movements and camera motion. Fig.~\ref{fig:qual_aotbench} further illustrates TEMPURA's ability to distinguish between captions describing temporally reversed events.

\input{sec/figure-latex/qualitative_figure_examples/fig_supp_tvbench}
\input{sec/figure-latex/qualitative_figure_examples/fig_supp_mbench}
\input{sec/figure-latex/qualitative_figure_examples/fig_supp_aotbench}

%% file: sec/figure-latex/fig_supp_aot_qualitative.tex
\begin{figure}[!ht]
    \centering
    \includegraphics[width=\textwidth]{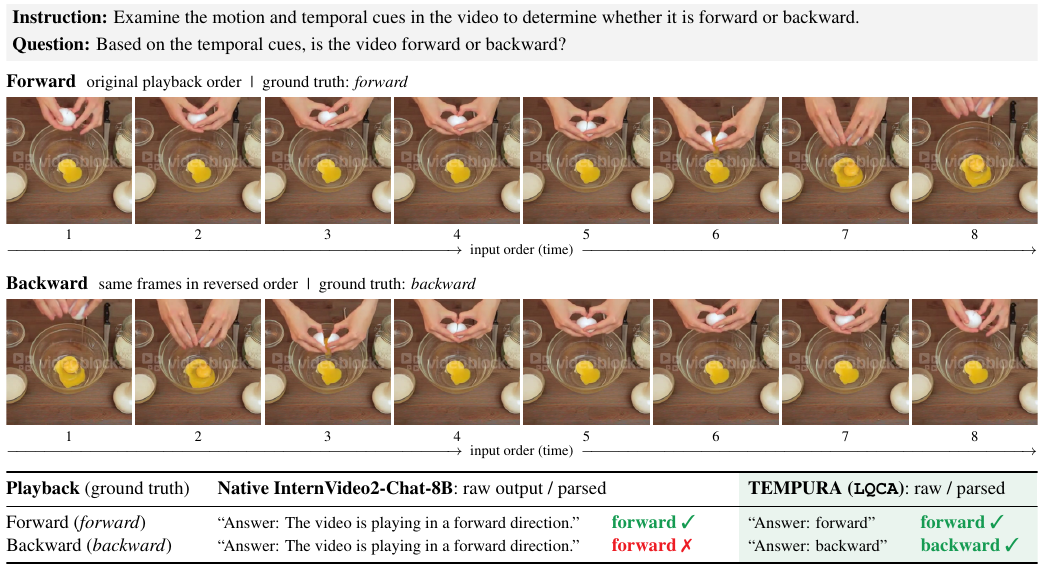}
    \caption{\textbf{Arrow-of-time reasoning: Cracking an egg.}
    In the forward clip, the eggshell opens and its contents
    fall into the bowl, whereas the backward clip depicts
    the reverse process. The native model predicts forward
    playback for both clips, while TEMPURA correctly
    distinguishes their temporal directions.}
    \label{fig:qual_ppb_00269}
\end{figure}

\clearpage

\begin{figure}[!ht]
    \centering
    \includegraphics[width=\textwidth]{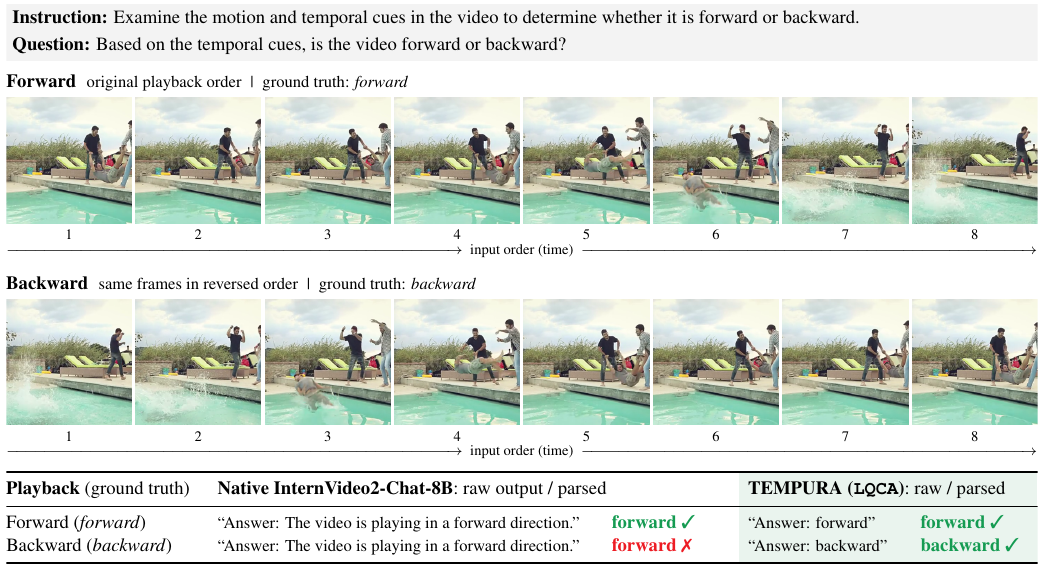}
    \caption{\textbf{Arrow-of-time reasoning: Throwing a person
    into a swimming pool.}
    The native model predicts forward playback regardless
    of the temporal direction of the action, whereas
    TEMPURA correctly identifies both the forward and
    backward clips.}
    \label{fig:qual_ppb_00315}
\end{figure}

\clearpage

\begin{figure}[!ht]
    \centering
    \includegraphics[width=\textwidth]{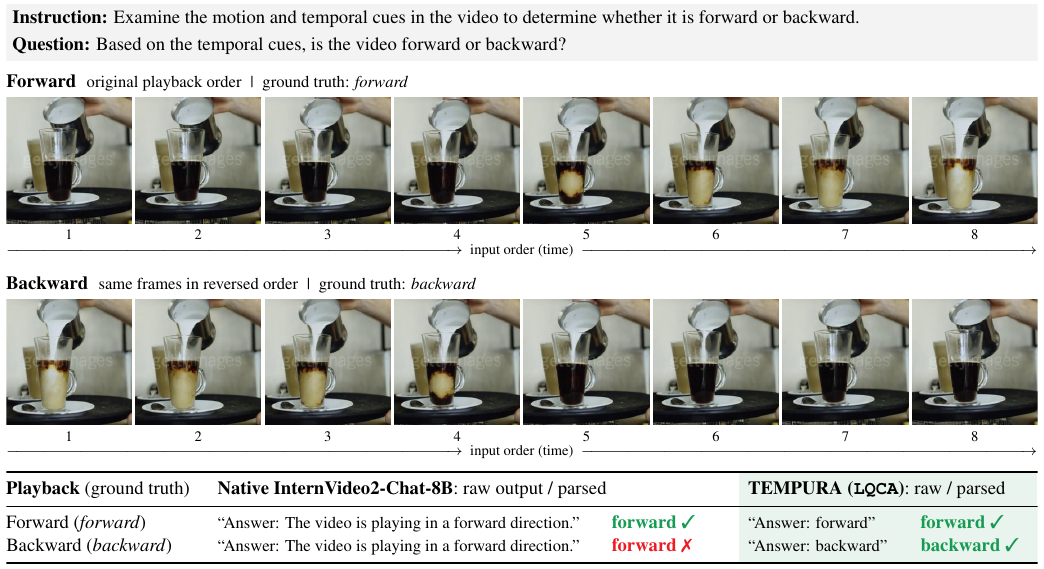}
    \caption{\textbf{Arrow-of-time reasoning: Mixing liquids.}
    The native model fails to distinguish between the
    forward and reversed sequences, predicting forward
    playback for both. In contrast, TEMPURA correctly
    identifies the temporal direction of each clip.}
    \label{fig:qual_ppb_00115}
\end{figure}

\clearpage

%% file: sec/figure-latex/qualitative_figure_examples/fig_supp_tvbench.tex
\begin{figure}[!ht]
    \centering
    \includegraphics[width=\textwidth]{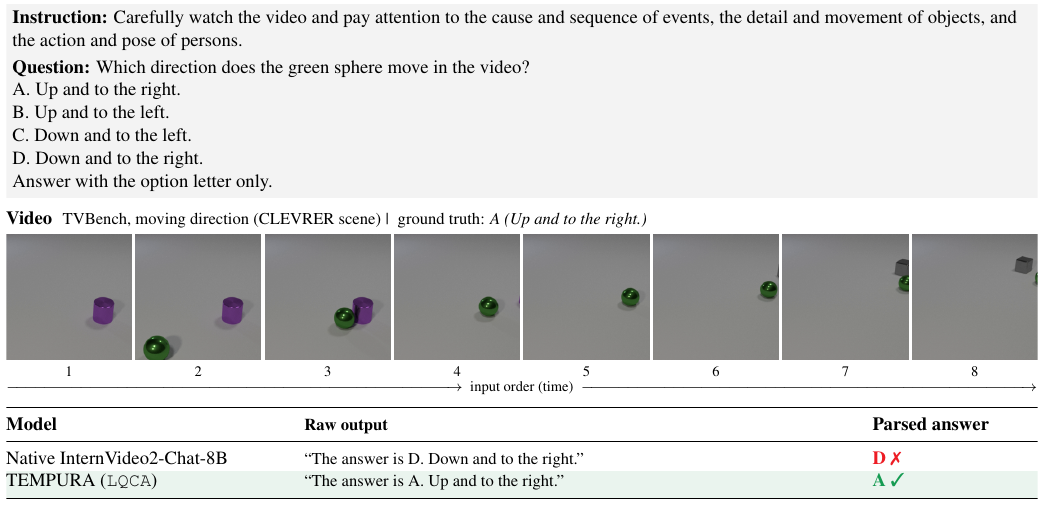}
    \caption{\textbf{Fine-grained motion understanding on TVBench~\cite{tvbench}}
    The green sphere moves upward and to the right across the video frames. The native \IVChat{}
    incorrectly predicts downward and rightward motion, whereas {\tempura} correctly identifies both components
    of the motion direction. Video source: CLEVRER via TVBench~\cite{tvbench}}
    \label{fig:qual_tvbench}
\end{figure}

\clearpage

%% file: sec/figure-latex/qualitative_figure_examples/fig_supp_mbench.tex
\begin{figure}[!ht]
    \centering
    \includegraphics[width=\textwidth]{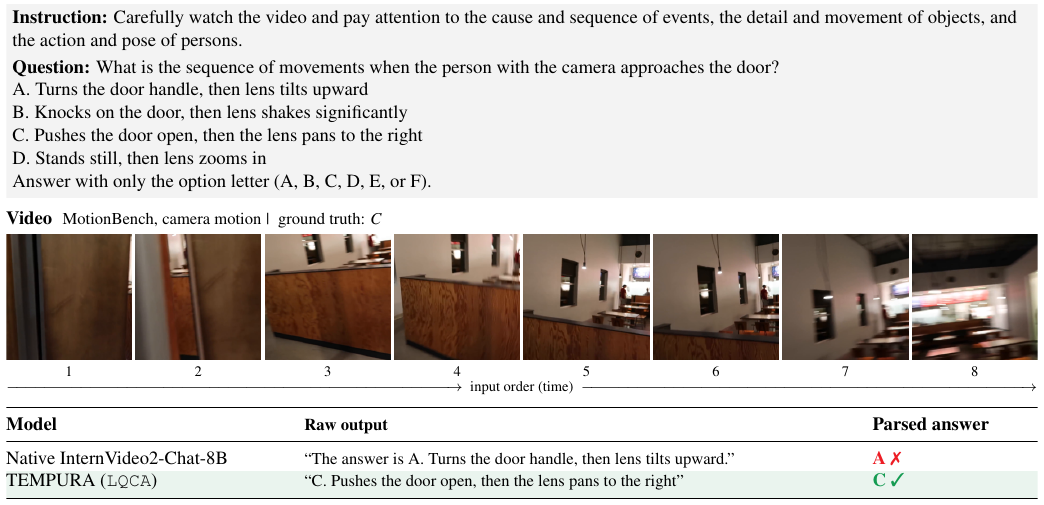}
    \caption{\textbf{Camera motion understanding on MotionBench~\cite{hong2025motionbench}}
    The door opens before the camera pans to the right. The native \IVChat{} incorrectly predicts that
    the door handle is turned and the camera tilts upward, whereas {\tempura} correctly identifies the sequence of movements. Video source: MotionBench~\cite{hong2025motionbench}.}
    \label{fig:qual_motionbench}
\end{figure}

\clearpage

%% file: sec/figure-latex/qualitative_figure_examples/fig_supp_aotbench.tex
\begin{figure}[!ht]
    \centering
    \includegraphics[width=\textwidth]{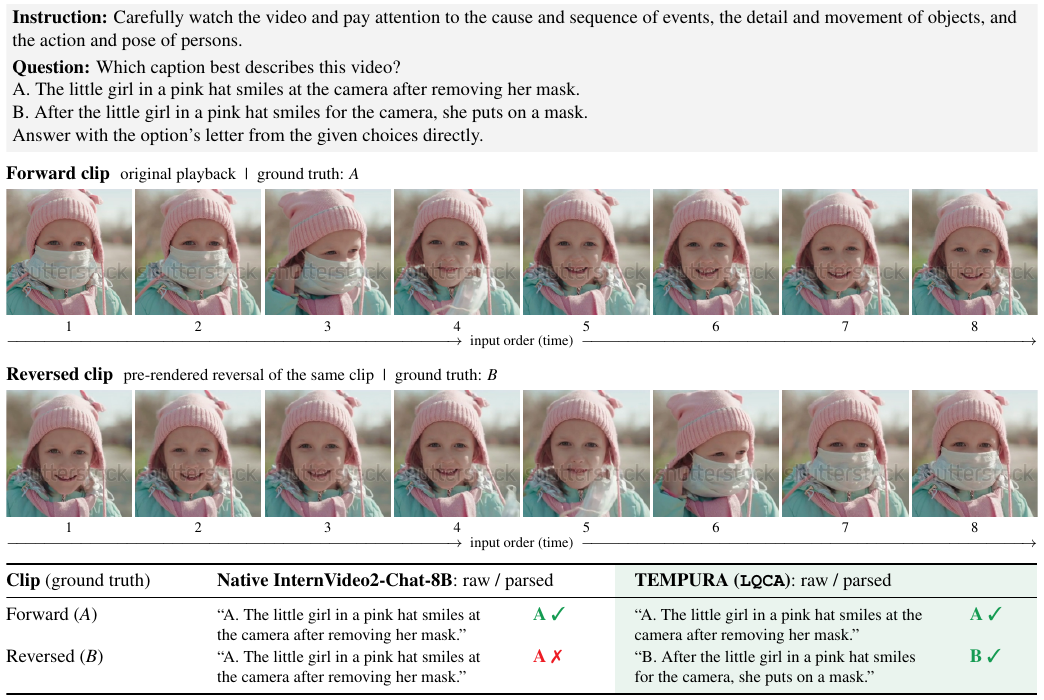}
    \caption{\textbf{Temporal event ordering on AoTBench~\cite{xue2026seeing}.}
    In the forward clip, the girl removes her mask before smiling, whereas the reversed clip depicts the opposite sequence. The native \IVChat{} selects the same caption for both clips, while {\tempura} correctly identifies the corresponding caption for each temporal direction. Video source: RTime via AoTBench (Shutterstock footage)~\cite{xue2026seeing}}
    \label{fig:qual_aotbench}
\end{figure}

\clearpage